%% file: main.tex
\documentclass[10pt,twocolumn,letterpaper]{article}

\usepackage{cvpr}              
\input{preamble}
\definecolor{cvprblue}{rgb}{0.21,0.49,0.74}
\usepackage[pagebackref,breaklinks,colorlinks,allcolors=cvprblue]{hyperref}

\def\confName{CVPR}
\def\confYear{2027}

\usepackage{amsmath,amssymb}
\usepackage{dblfloatfix,cuted,capt-of}

\newcommand{\sg}{\operatorname{sg}}

\newcommand{\JSD}{D_{\mathrm{JSD}}}
\newcommand{\on}{\mathrm{on}}
\newcommand{\off}{\mathrm{off}}
\newcommand{\inn}{\mathrm{in}}
\newcommand{\out}{\mathrm{out}}
\newcommand{\vocab}{\mathcal{V}}

\usepackage{lineno}
\providecommand{\methodname}{TROVE}
\usepackage{booktabs,array,multirow,xcolor,colortbl,tabularx}
\definecolor{ExpGroup}{RGB}{235,246,255}
\definecolor{ExpRepro}{RGB}{242,249,255}

\usepackage{graphicx}
\usepackage{tcolorbox}

\tcbuselibrary{skins}

\definecolor{DatasetGroup}{RGB}{239,233,245}

\definecolor{CaseBlue}{RGB}{219,233,247}
\definecolor{CasePurple}{RGB}{235,227,248}
\definecolor{CaseGreen}{RGB}{225,239,232}
\definecolor{CaseOrange}{RGB}{250,235,213}
\definecolor{CaseBorder}{RGB}{145,151,158}
\definecolor{CaseText}{RGB}{45,55,70}

\title{Meta-Learning for Token-level Visual Evidence Selection \\ in On-Policy Self-Distillation}

\author{
    \textbf{Shouang Wei}\textsuperscript{1,2}, 
    \textbf{Shuzhen Bi}\textsuperscript{4}, 
    \textbf{Renzhong Li}\textsuperscript{2,3},\\
    \textbf{Dongming Han}\textsuperscript{2,3},
    \textbf{Sen Cui}\textsuperscript{5}, \textbf{Zhikang Chen}\textsuperscript{5},
    \textbf{Xin Lin}\textsuperscript{1,$\dagger$},
    \textbf{Min Zhang}\textsuperscript{1,$\ddagger$,$\dagger$}\\
    \textsuperscript{1}East China Normal University,
    \textsuperscript{2}HiThink,
    \textsuperscript{3}Zhejiang University,
    \textsuperscript{4}USTC,
    \textsuperscript{5}Tsinghua University
    \\
    \small \textsuperscript{$\ddagger$}Project leader \quad 
    \href{shouangwei@stu.ecnu.edu.cn}{shouangwei@stu.ecnu.edu.cn} \quad
    \textsuperscript{$\dagger$}Corresponding authors: \href{mailto:mzhang@cs.ecnu.edu.cn}{mzhang@cs.ecnu.edu.cn}, \href{xlin@cs.ecnu.edu.cn}{xlin@cs.ecnu.edu.cn}
}

\begin{document}
\maketitle
\begin{abstract}
Recent studies use on-policy self-distillation (OPSD) to address the tendency of multimodal large language models (MLLMs) to overlook critical local details by giving teachers privileged inputs via \textbf{pixel-level} operations such as cropping and magnification.
However, constructing evidence from contiguous regions includes irrelevant content and does not assess whether evidence improves learning.
We propose \methodname{}, a meta-learning framework for \textbf{token-level} visual evidence selection.
A question-conditioned visual evidence router assigns continuous weights to tokens from local views, constructing more targeted privileged evidence for teacher supervision.
Since visual relevance does not necessarily imply effective supervision, we introduce bilevel optimization to align evidence selection with gains in student performance.
In the inner loop, the evidence-enhanced teacher supervises the student through OPSD along student-generated trajectories.
In the outer loop, two virtual distillation updates start from the same student state, with the teacher receiving or withholding selected evidence.
A causal contrast loss on correct-answer probabilities and an answer cross-entropy loss, evaluated on a separate batch, jointly optimize Router through virtual updates.
Alternating student and router updates progressively refine evidence selection and teacher supervision, helping the student better exploit critical visual details.
\methodname{} achieves average accuracies of 81.49\% across six visual understanding benchmarks and 88.41\% across four out-of-distribution (OOD) benchmarks, exceeding the SOTA baseline by 1.81 and 2.31 percentage points, respectively.
Ablation studies confirm the effectiveness of core components. Code is available at \url{https://github.com/ECNU-RAIL/TROVE}.

\end{abstract}

\input{Section/Introduction}
\input{Section/RelatedWork}
\input{Section/Preliminaries}

\input{Section/Method}
\input{Section/Experiments}

\input{Section/Conclusion}

\subsection*{LLM Use Statement}
We used pretrained language and multimodal models as experimental components:
Qwen3.5-9B served as the base model for our student and teacher,
and gpt-oss-120b was used to assess the semantic equivalence of model answers and reference answers.
We also used large language models to assist with language editing, literature searches, and code revision.
We reviewed all AI-assisted content and took full responsibility for the final paper.

{
    \small
    \bibliographystyle{ieeenat_fullname}
    \bibliography{main}
}

\input{Section/Appendix}
\end{document}

%% file: Section/Introduction.tex
\providecommand{\methodname}{Meta-OPD}

\section{Introduction}
\label{sec:introduction}


Recent studies have adopted on-policy self-distillation (OPSD) to address a limitation of multimodal large language models (MLLMs): they often overlook visual details relevant to the input question, resulting in errors in visual understanding and reasoning~\citep{zhao2026self,hubotter2026reinforcement,Ke_2025_ICCV,Yin_2025_ICCV}. These methods construct privileged visual evidence for the teacher through \textbf{pixel-level operations}, such as cropping and magnifying question-relevant image regions~\citep{yuan2026vision,bi2026opd,sirko2026opd,zhu2026rp}. By making local details more accessible to the teacher, this evidence strengthens its supervision of the student along student-generated response trajectories, helping the student better exploit critical visual information. However, selecting evidence as contiguous image regions inevitably retains surrounding content that may be irrelevant to the question, and does not establish whether the selected evidence helps students develop their visual understanding.

\begin{figure}[t]
    \centering
    \includegraphics[width=0.47\textwidth]{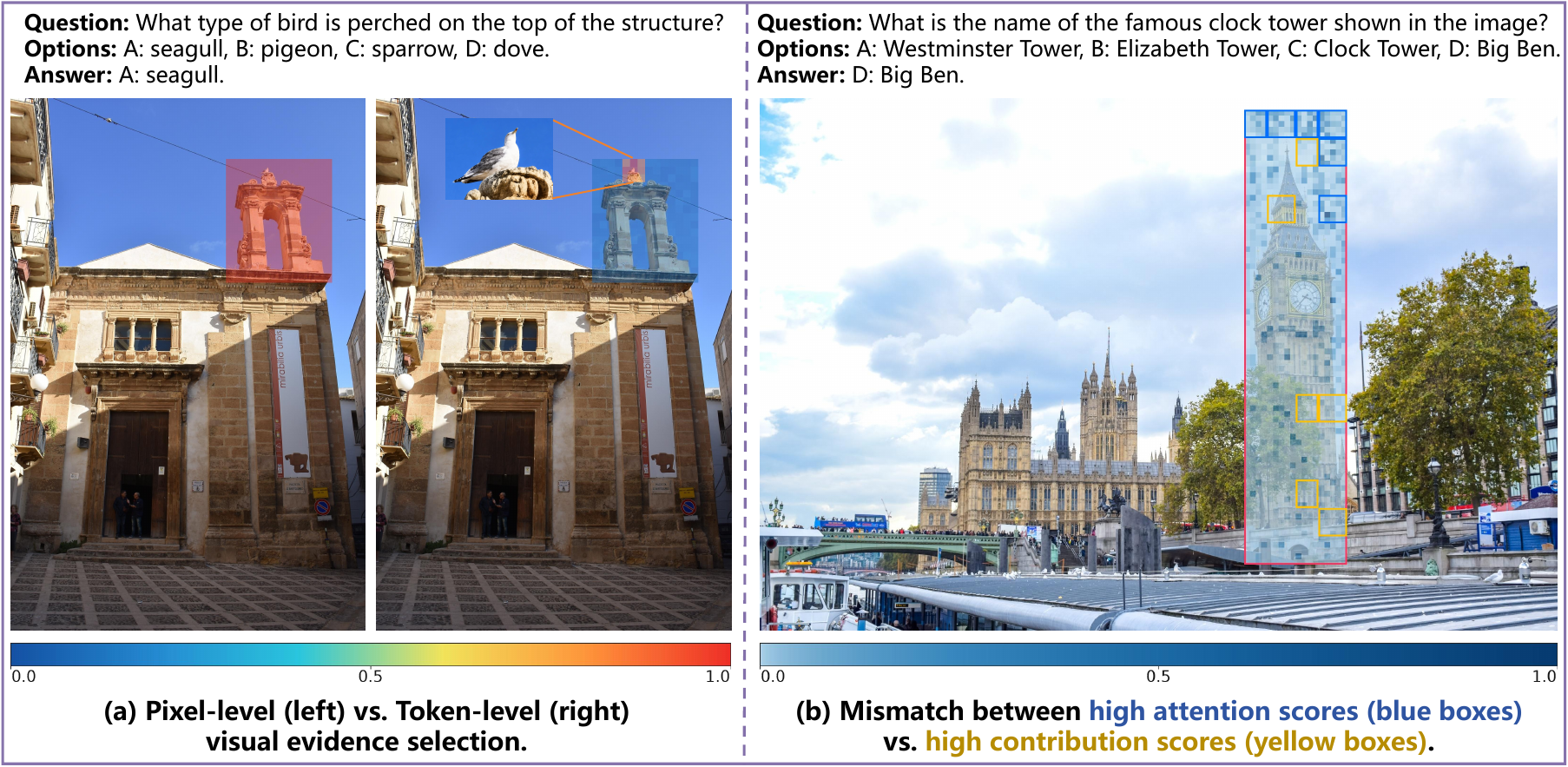}
 \caption{
\textbf{Motivating experiments for token-level visual evidence selection.} (a) Token-level weighting emphasizes the seagull within a crop that also contains surrounding content. (b) The top 10\% of regions by attention to question tokens (blue) and by contribution to correct answer prediction (yellow) differ. }

    \label{fig:visual_evidence}
    \vspace{-6mm}
\end{figure}

Figure~\ref{fig:visual_evidence} illustrates why privileged visual evidence should be both targeted and evaluated through its effect on student learning. In Figure~\ref{fig:visual_evidence}(a), a pixel-level crop retains parts of the structure around the seagull, while question-conditioned token weighting emphasizes the bird within the same crop. Yet more focused evidence does not necessarily provide better supervision. In Figure~\ref{fig:visual_evidence}(b), the regions that receive the most attention from question tokens differ from those whose removal most reduces the model’s probability of the correct answer. This discrepancy limits the use of attention as a proxy for identifying useful evidence. For on-policy self-distillation, the relevant question is whether giving the teacher the selected evidence leads to better student predictions after a distillation update.

To address these challenges, we propose \methodname{}, an on-policy self-distillation method based on bilevel optimization.
In the inner loop, we introduce a visual evidence router (Router).
Router combines the question with visual token features and spatial positions from local views to compute an importance weight for each visual token.
We then apply these weights to the corresponding visual tokens, using the weighted tokens as visual evidence for the teacher.
The teacher uses this evidence to supervise the student through OPSD along student-generated response trajectories, thereby updating the student model.
In the outer loop, we construct two virtual distillation branches, both starting from the student model before its inner-loop update.
The two branches differ in whether the teacher receives Router-selected visual evidence.
The student model then undergoes one virtual OPSD update in each branch.
On the outer-loop batch, we compare the two updated students' probabilities of the correct answer.
We train Router using the resulting causal contrast loss and the answer cross-entropy (CE) loss from the evidence branch.
As the inner and outer loops alternate, Router gradually learns to select visual tokens that contribute more to correct answer prediction.
Teacher supervision continuously improves, helping the student better use critical visual evidence.

Our main contributions are as follows.
\begin{itemize}
    \item We introduce a paradigm shift in constructing privileged visual information, from pixel-level operations to token-level weighting.
    By assigning continuous weights to visual tokens from local views, our method emphasizes critical visual content and suppresses redundant information.

    \item We propose \methodname{}, an on-policy self-distillation method based on bilevel optimization.
    The inner loop uses OPSD to update the student under teacher supervision enhanced by visual evidence from Router.
    The outer loop optimizes Router using causal contrast and answer cross-entropy losses based on student performance after virtual updates.
    Through alternating updates, Router learns to select visual tokens that better support correct predictions, improving teacher supervision and helping the student exploit critical visual evidence.

    \item We evaluate \methodname{} against 22 baseline models on six visual understanding benchmarks and 10 baseline models on four out-of-distribution (OOD) benchmarks.
    Our method outperforms the strongest baselines by 1.39 and 2.31 percentage points, respectively.
    Ablation studies further validate the effectiveness of the core components.
\end{itemize}

\begin{figure*}[t]
    \centering
    \includegraphics[width=1.0\textwidth]{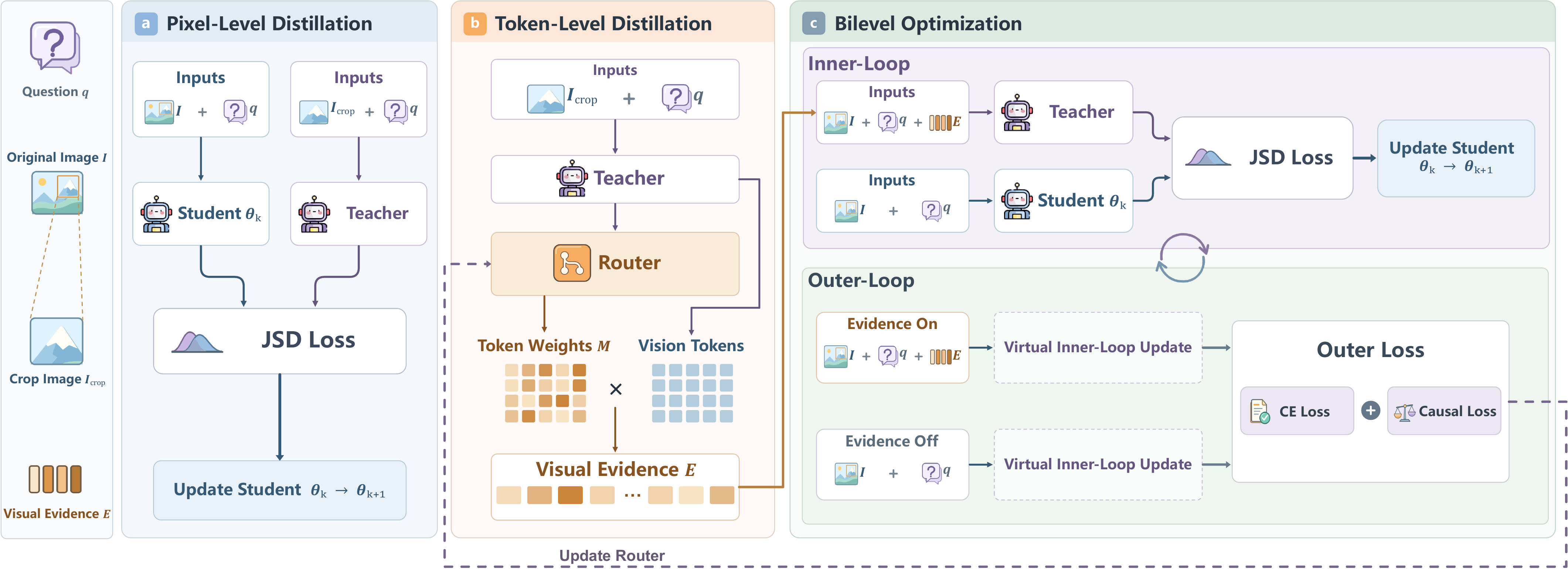}
    \caption{Overview of \methodname{}, our proposed on-policy self-distillation method based on bilevel optimization.}
    \label{fig:framework}
\end{figure*}

%% file: Section/RelatedWork.tex
\section{Related Work}
\label{sec_related_work}

\textbf{Visual Understanding in Multimodal Large Language Models.}
\label{sec_related_visual_perception}
MLLMs often need to identify and use local details for visual reasoning.
Recent studies mainly explore image processing during inference and training with visual tools.
At inference time, some methods use region partitioning, visual search, and local zooming to expose details that full image understanding may miss~\citep{wu2024v,wang2025divide,shen-etal-2025-zoomeye}.
Other methods use visual edits such as highlighting and masking, or aggregate local descriptions from different regions to extract and integrate information needed for the task~\citep{pmlr-v267-fu25d,Peng_2025_CVPR}.
During training, some methods use reinforcement learning to optimize visual tool use, enabling models to acquire visual information based on task requirements~\citep{zheng2026deepeyes,NEURIPS2025_0c38f547}.
Other methods use image processing code or traces of multi-step tool use for supervised fine-tuning, teaching models to select and execute suitable operations~\citep{zhang2025thymethinkimages,Ke_2025_ICCV,Yin_2025_ICCV}.
These methods improve how models acquire and use visual information, but repeated tool calls and image processing increase inference cost and latency.
Therefore, we propose \methodname{}, which uses self-distillation during training to internalize visual evidence use in model parameters and improve visual reasoning without adding inference overhead.

\textbf{Visual On-Policy Self-Distillation.}
\label{sec_related_visual_opd}
Recent studies explore on-policy self-distillation for multimodal vision tasks~\citep{zhao2026self,hubotter2026reinforcement}.
Its core idea provides the teacher with privileged visual information unavailable to the student.
Existing methods fall into three groups based on how they construct this information.
The first group uses continuous image regions to provide the teacher with question-relevant local details and spatial cues through cropping, magnification, or spatial prompts~\citep{yuan2026vision,sirko2026opd,tian2026vicur}.
The second group creates a visual observation gap between teachers and students.
The teacher observes a complete or high-resolution image, while the student learns from a perturbed or lower-resolution image~\citep{li2026self,zhu2026rp}.
The third group compares teacher predictions when visual content is preserved or masked, constructing supervision that reflects the role of visual information~\citep{bi2026opd,liang2026visual}.
However, existing methods can introduce redundant content and do not directly assess whether selected evidence improves student learning.
To address them, we propose \methodname{}, an on-policy self-distillation method based on bilevel optimization.
Our method shifts visual evidence selection from the pixel level to the token level, helping the model focus on key visual regions and learn to select evidence that supports correct answering based on the student's updated answer predictions.

%% file: Section/Preliminaries.tex
\section{Preliminaries}
\label{sec:preliminaries}

\textbf{On-Policy Self-Distillation.}
\label{sec:prelim-opsd}
On-policy self-distillation (OPSD) initializes the student and teacher models from the same pretrained model~\citep{zhao2026self}.
The teacher receives privileged information unavailable to the student, creating an information gap between the two models.
The student then generates an on-policy response trajectory, and both models compute predictive distributions at each output-token position using their respective inputs.
OPSD updates the student by minimizing a divergence that drives the student's predictive distribution toward the teacher's.
Formally, for a visual understanding task with image $I_i$ and question $q_i$, the student generates an on-policy rollout as follows:
\begin{equation}
\scalebox{0.82}{$\displaystyle
\hat{y}_i\sim p_{\theta}(\cdot\mid I_i,q_i),
$}
\label{eq:prelim-rollout}
\end{equation}
where $\theta$ denotes the student model parameters.

At each prefix $\hat{y}_{i,<t}$ in this trajectory, the student and teacher predictive distributions are given by:
\begin{equation}
\scalebox{0.82}{$\displaystyle
\begin{aligned}
p^S_{i,t}(v)
&=p_{\theta}(v\mid I_i,q_i,\hat{y}_{i,<t}),\\
p^T_{i,t}(v)
&=p_{\bar{\theta}}(v\mid I_i,q_i,E_i,\hat{y}_{i,<t}),
\qquad v\in\mathcal V,
\end{aligned}
$}
\label{eq:prelim-distributions}
\end{equation}
where $\bar{\theta}$ denotes the teacher model parameters, $\mathcal V$ denotes the output vocabulary, and $E_i$ denotes the privileged information provided to the teacher.

In this paper, we use the Jensen-Shannon divergence to implement the OPSD objective:
\begin{equation}
\scalebox{0.82}{$\displaystyle
\mathcal{L}_{\mathrm{OPSD}}
=
\frac{1}{|\mathcal T_i|}
\sum_{t\in\mathcal T_i}
\JSD\left(p^S_{i,t},p^T_{i,t}\right),
$}
\label{eq:prelim-opsd-loss}
\end{equation}
where $\mathcal T_i$ denotes the valid response positions for sample $i$.

%% file: Section/Method.tex
\section{Method}
\label{sec:method}

\subsection{Overview}
\label{sec:overview}

As shown in Figure~\ref{fig:framework}, the left panel presents a visual OPSD method that constructs privileged evidence through pixel-level image operations.
The method crops or magnifies continuous image regions related to the question and provides the processed regions to the teacher.
The teacher receives this visual information and supervises the student through OPSD along the student's generated response trajectory.
However, pixel-level operations can retain redundant content unrelated to the question.
Even a relevant region may not improve the student's correct prediction.

To address this issue, we propose \methodname{}, a visual on-policy self-distillation framework based on bilevel optimization for visual evidence selection and student learning.
The middle and right panels present the \methodname{} framework.
The middle panel constructs token-level visual evidence.
The Router assigns weights to visual tokens from the local view and the question.
It combines the weighted tokens into visual evidence for the teacher.
After constructing the visual evidence, \methodname{} uses the bilevel process shown in the right panel to alternate student and Router updates, linking evidence selection to the student's post-update learning performance.
In the inner loop, the teacher receives the original image, question, and Router-constructed evidence.
The student receives the original image and question.
Both models compute predictive distributions along the student's generated response trajectory.
OPSD then updates the student by aligning these distributions during each iteration.

The outer loop starts from the same student state before the inner-loop update.
It constructs two virtual OPSD branches where the teacher receives or withholds Router-constructed evidence.
The student completes one virtual update in each branch.
On an outer-loop batch, we compare the updated students' correct-answer probabilities and use their difference to define the causal contrast loss.
We combine it with the answer cross-entropy loss to update the router.
The router then selects visual evidence that better supports student learning in subsequent iterations.

\subsection{Bilevel Optimization Objectives}
\label{sec:bilevel}

\methodname{} uses bilevel optimization to alternate between updating the student model and updating the Router.
In the inner loop, visual evidence from the Router strengthens the teacher's supervision, which guides the student's update.
The outer loop optimizes the Router based on the student's performance after an update.
In the next inner loop, the updated Router selects visual evidence for teacher supervision that better supports correct student answers, thereby improving the student's visual understanding.

To implement these alternating updates, we define the inner and outer optimization objectives.
In the inner loop, we keep the Router parameters $\phi$ fixed.
The Router selects visual evidence for the teacher. For each prefix of the student-generated response, the teacher uses this evidence to compute the target distribution.
The inner-loop objective is to minimize the JSD between the student's and the teacher's predictive distributions over the batch $\mathcal B_{\inn}$:
\begin{equation}
\scalebox{0.82}{$\displaystyle
\min_{\theta}\quad
\mathcal L_{\inn}^{\on}(\theta,\phi;\mathcal B_{\inn}),
$}
\label{eq:bilevel-inner}
\end{equation}
where $\theta$ denotes the student parameters and $\on$ indicates that the teacher receives additional visual evidence.
We compute this loss by averaging the per-sample OPSD loss in Eq.~\eqref{eq:prelim-opsd-loss} over the inner-loop batch.

In the outer loop, we construct two branches according to whether the teacher receives the additional visual evidence constructed by the Router ($\on$) or not ($\off$).
Both branches start from the same student state before the current inner-loop update.
In each branch, we perform one virtual OPSD update of the student.
We then evaluate both updated students on the same outer-loop batch $\mathcal B_{\out}$.
We denote the mean probabilities they assign to the reference answers in this batch by $p_{\on}(\phi)$ and $p_{\off}$, respectively.
We construct the causal contrast loss from this probability difference and add it to the answer cross-entropy loss from the evidence branch to form the Router objective:
\begin{equation}
\scalebox{0.82}{$\displaystyle
\min_{\phi}\quad
\underbrace{
\mathcal L_{\mathrm{CE}}^{\on}\bigl(\theta_k^{\on}(\phi)\bigr)
+
\mathcal L_{\mathrm{causal}}\bigl(p_{\on}(\phi),p_{\off}\bigr)
}_{\mathcal L_{\out}(\phi;\mathcal B_{\out})},
$}
\label{eq:bilevel-outer}
\end{equation}
where $\theta_k^{\on}(\phi)$ denotes the student parameters after one virtual update in the evidence branch at iteration $k$.

\subsection{Inner-loop Student Update}
\label{sec:inner}

At iteration $k$, the inner loop uses OPSD to update the student parameters from $\theta_k$ to $\theta_{k+1}$, while keeping the teacher parameters $\bar{\theta}_k$ and the Router parameters $\phi_k$ fixed.
For each sample $i$ in the inner-loop batch $\mathcal B_{\inn}$, the student generates a response from the original image $I_i$ and question $q_i$.
The teacher receives the same image and question, along with visual evidence $E_i$ constructed by the Router.
At each response position $t$, the student and teacher compute predictive distributions on the same prefix $\hat{y}_{i,<t}$ according to Eq.~\eqref{eq:prelim-distributions}, denoted by $p^S_{i,t}$ and $p^{T,\on}_{i,t}$, respectively.

Based on these predictive distributions, we compute the JSD between the student and teacher at each valid response position.
We first average over response positions and then over samples in $\mathcal B_{\inn}$ to obtain the inner-loop distillation loss:
\begin{equation}
\scalebox{0.82}{$\displaystyle
\mathcal L_{\inn}^{\on}(\theta,\phi_k;\mathcal B_{\inn})
=
\frac{1}{|\mathcal B_{\inn}|}
\sum_{i\in\mathcal B_{\inn}}
\frac{1}{|\mathcal T_i|}
\sum_{t\in\mathcal T_i}
\JSD\!\left(p^S_{i,t},p^{T,\on}_{i,t}\right).
$}
\label{eq:inner-distillation}
\end{equation}
The inner loop minimizes this loss to update the student parameters from $\theta_k$ to $\theta_{k+1}$.

\subsection{Outer-loop Router Update}
\label{sec:outer}

To assess how the teacher's use of visual evidence $E_i$ affects student learning, the outer loop compares the student's answer predictions after separate updates with evidence ($\on$) and without evidence ($\off$) branches.
Specifically, both branches use the same inner-loop batch $\mathcal B_{\inn}$ and the same student-generated responses $\hat y_i$.
Each branch computes its distillation loss using Eq.~\eqref{eq:inner-distillation}.
Only the $\off$ branch replaces the teacher distribution with $p^{T,\off}_{i,t}=p_{\bar{\theta}_k}(\cdot\mid I_i,q_i,\hat y_{i,<t})$.
Both branches start from the student parameters $\theta_k$ before the inner-loop update, and each performs one virtual OPSD update, yielding $\theta_k^{\on}(\phi)$ and $\theta_k^{\off}$, respectively.

We then give both updated students the original image $I_i$ and question $q_i$ for each sample in the outer-loop batch $\mathcal B_{\out}$.
We compute the mean probability that each student assigns to the reference answers $a_i$ as follows.
\begin{equation}
\scalebox{0.82}{$\displaystyle
\begin{aligned}
p_{\on}(\phi)
&=\frac{1}{|\mathcal B_{\out}|}
  \sum_{i\in\mathcal B_{\out}}
  p_{\theta_k^{\on}(\phi)}(a_i\mid I_i,q_i),\\
p_{\off}
&=\frac{1}{|\mathcal B_{\out}|}
  \sum_{i\in\mathcal B_{\out}}
  p_{\theta_k^{\off}}(a_i\mid I_i,q_i).
\end{aligned}
$}
\label{eq:answer-prob}
\end{equation}

We use these two mean probabilities to construct the causal contrast loss as follows.
\begin{equation}
\scalebox{0.82}{$\displaystyle
\mathcal L_{\mathrm{causal}}
=
\log\!\left(1+\exp\!\left(\sg[p_{\off}]-p_{\on}(\phi)\right)\right),
$}
\label{eq:causal-loss}
\end{equation}
where $\sg[\cdot]$ denotes the stop-gradient operator.
The sign of $\Delta_k=p_{\on}(\phi)-p_{\off}$ indicates whether providing visual evidence to the teacher increases or decreases the mean probability that the updated student assigns to the reference answers relative to the $\off$ branch.
We minimize this causal contrast loss to guide the Router toward visual evidence that helps the student predict the reference answers.

We add an answer cross-entropy loss to the causal contrast loss to increase the probability the updated student in the $\on$ branch assigns to each reference answer token.
\begin{equation}
\scalebox{0.82}{$\displaystyle
\mathcal L_{\mathrm{CE}}^{\on}
=
-\frac{1}{|\mathcal B_{\out}|}
\sum_{i\in\mathcal B_{\out}}
\frac{1}{A_i^+}\sum_{t=1}^{A_i^+}
\log p_{\theta_k^{\on}(\phi)}
\!\left(a_{i,t}^+\mid I_i,q_i,a_{i,<t}^+\right),
$}
\label{eq:outer-ce}
\end{equation}
where $a_i^+$ denotes the reference answer sequence for sample $i$, and $A_i^+$ denotes its length.

Following Eq.~\eqref{eq:bilevel-outer}, the outer loop minimizes the sum of the two losses to update the Router parameters from $\phi_k$ to $\phi_{k+1}$.
After updating the student and the Router, we update the teacher using an exponential moving average (EMA) of the student parameters $\theta_{k+1}$ from the inner loop.
This yields the teacher parameters $\bar{\theta}_{k+1}$ for the next iteration.

\begin{table*}[!t]
\centering
\caption{Accuracy (\%) on six fine-grained visual understanding benchmarks.
Average denotes the arithmetic mean across the six benchmarks, and N/A denotes unavailable parameter counts.
Bold and underlined values indicate the best and second-best results, respectively.
Light-blue cells denote our reproduced results, the blue row denotes our method, and all other results come from the respective papers.}
\label{tab:main-results}
\begingroup
\setlength{\tabcolsep}{4pt}
\renewcommand{\arraystretch}{1.13}
\fontsize{8}{10}\selectfont
\begin{tabularx}{\textwidth}{@{}lc*{7}{>{\centering\arraybackslash}X}@{}}
\toprule
Model / Method & Params. & \shortstack{V*\\Bench} & \shortstack{Zoom\\Bench} & \shortstack{HR-Bench\\4K} & \shortstack{HR-Bench\\8K} & \shortstack{MME-RW\\EN} & \shortstack{MME-RW\\CN} & Average \\
\midrule

\rowcolor{DatasetGroup}
\multicolumn{9}{c}{\textbf{Closed-source Multimodal Models}} \\
GPT-5.2~\citep{openai2025gpt52} & \textcolor{gray}{N/A} & 79.06 & 50.89 & 81.12 & 78.38 & 72.60 & 68.80 & 71.81 \\
GPT-5.4~\citep{openai2026gpt54} & \textcolor{gray}{N/A} & 76.96 & 52.66 & 84.00 & 77.88 & 74.20 & 70.93 & 72.77 \\
Gemini-3.1-Pro~\citep{google2026gemini31pro} & \textcolor{gray}{N/A} & 87.96 & 61.18 & \underline{89.63} & \textbf{86.88} & \textbf{76.53} & \underline{73.31} & 79.25 \\
Gemini-3.5-Flash~\citep{google2026gemini35flash} & \textcolor{gray}{N/A} & 89.01 & 61.42 & 89.12 & \underline{86.62} & 75.31 & \textbf{73.97} & 79.24 \\

\midrule
\rowcolor{DatasetGroup}
\multicolumn{9}{c}{\textbf{Open-source Multimodal Models}} \\
DeepEyes~\citep{zheng2026deepeyes} & 7B & 85.86 & 46.51 & 75.13 & 72.63 & 64.10 & 64.09 & 68.05 \\
Thyme~\citep{zhang2025thymethinkimages} & 7B & 82.20 & 45.09 & 77.00 & 72.00 & 64.80 & 64.59 & 67.61 \\
DeepEyesV2~\citep{hong2026deepeyesv2} & 7B & 81.68 & 44.97 & 77.88 & 73.75 & 64.90 & 65.07 & 68.04 \\
SenseNova-MARS~\citep{chng2025sensenova} & 8B & 92.15 & 47.81 & 83.13 & 78.38 & 67.90 & 68.90 & 73.05 \\
MiMo-VL-RL~\citep{yue2025mimo} & 7B & 83.25 & 45.68 & 73.50 & 69.38 & 62.73 & 55.89 & 65.07 \\
Qwen3-VL-Instruct~\citep{bai2025qwen3} & 8B & 84.82 & 42.96 & 79.63 & 75.25 & 63.19 & 64.61 & 68.41 \\
ZwZ~\citep{pmlr-v306-wei26j} & 8B & 87.96 & 56.69 & 83.63 & 81.75 & 66.57 & 68.09 & 74.12 \\
MiniCPM-V-4.5~\citep{yu2026minicpm} & 9B & 70.68 & 42.60 & 69.63 & 61.50 & 62.65 & 61.64 & 61.45 \\
GLM-4.6V~\citep{hong2025glm} & 106B & 86.91 & 50.06 & 82.13 & 78.88 & 65.57 & 65.62 & 71.53 \\
Qwen3-VL-Instruct~\citep{bai2025qwen3} & 235B & 91.10 & 56.09 & 86.13 & 80.38 & 71.74 & 69.04 & 75.75 \\
Qwen3.5~\citep{qwen35blog} & 397B & 87.96 & 57.16 & 89.38 & 85.50 & 74.82 & 69.82 & 77.44 \\
Kimi-K2.6~\citep{kimi2026k26} & 1T & 88.48 & 53.14 & 81.88 & 78.00 & 69.22 & 66.13 & 72.81 \\

\midrule
\rowcolor{DatasetGroup}
\multicolumn{9}{c}{\textbf{Models Trained from Qwen3.5-9B}} \\
Qwen3.5 (Vanilla)~\citep{qwen35blog} & 9B & 82.72 & 52.07 & 85.75 & 80.63 & 71.40 & 67.67 & 73.37 \\
Vision-OPD~\citep{yuan2026vision} & 9B & 94.76 & 65.80 & 88.13 & 85.50 & 73.40 & 70.46 & 79.68 \\
Where-OPD~\citep{sirko2026opd} & 9B & 87.78 & 51.99 & 86.38 & 84.67 & \cellcolor{ExpRepro}71.29 & \cellcolor{ExpRepro}71.02 & \cellcolor{ExpRepro}75.52 \\
$S^{2}$VOPD~\citep{li2026self} & 9B & 90.58 & 56.92 & 85.12 & 82.50 & 74.31 & 72.22 & 76.94 \\
VisionRL2~\citep{shi2026region} & 9B & \underline{95.30} & \underline{68.40} & 86.80 & 86.10 & 73.40 & 70.60 & \underline{80.10} \\
OPD-V~\citep{bi2026opd} & 9B & \cellcolor{ExpRepro}92.67 & \cellcolor{ExpRepro}63.79 & \cellcolor{ExpRepro}83.13 & \cellcolor{ExpRepro}81.50 & \cellcolor{ExpRepro}71.37 & \cellcolor{ExpRepro}71.02 & \cellcolor{ExpRepro}77.25 \\
\addlinespace[1.5pt]
\rowcolor{ExpGroup}
\textbf{\methodname{} (Ours)} & 9B & \textbf{96.34} & \textbf{68.52} & \textbf{89.88} & 86.13 & \underline{75.32} & 72.77 & \textbf{81.49} \\
\bottomrule
\end{tabularx}
\endgroup
\end{table*}

\subsection{Visual Evidence Construction}
\label{sec:evidence}

We introduce a learnable Router that assigns weights to visual tokens and uses the weighted tokens to construct visual evidence $E_i$ for the teacher. 
To construct this evidence, we first represent the local view as a sequence of visual tokens.
For sample $i$, the teacher's visual encoder $\mathcal F_{\mathrm{vis}}$ encodes the local view $I_i^{\mathrm{scr}}$ into $C_i$ visual tokens:
\begin{equation}
\scalebox{0.82}{$\displaystyle
U_i=\mathcal F_{\mathrm{vis}}(I_i^{\mathrm{scr}})
=[u_{i,1},\ldots,u_{i,C_i}]^\top
\in\mathbb R^{C_i\times d_v},
$}
\label{eq:visual-encoding}
\end{equation}
where $u_{i,c}$ denotes the $c$-th visual token, and $d_v$ denotes the feature dimension of its representation.

To condition the visual token weights on the question, we pass the visual tokens and the text embeddings of $q_i$ to the teacher's decoder.
We average the final-layer hidden states of both token types to obtain a joint representation of the local view and question:
\begin{equation}
\scalebox{0.82}{$\displaystyle
h_i=\sg\!\left[
\frac{1}{|\mathcal P_i|}
\sum_{\ell\in\mathcal P_i}H^T_{i,\ell}
\right]
\in\mathbb R^{d_t},
$}
\label{eq:context}
\end{equation}
where $\mathcal P_i$ denotes the positions of the visual and question tokens, $H^T_{i,\ell}$ denotes the teacher decoder's final-layer hidden state at position $\ell$, and $d_t$ denotes its dimension.

To obtain a global representation of the local view, the Router projects each visual token into a $d_h$-dimensional space and averages the resulting representations:
\begin{equation}
\scalebox{0.82}{$\displaystyle
k_{i,c}=W_u u_{i,c},
\qquad
g_i=\frac{1}{C_i}\sum_{c=1}^{C_i}k_{i,c},
$}
\label{eq:token-projection}
\end{equation}
where $k_{i,c}$ denotes the projected representation of the $c$-th visual token in the $d_h$-dimensional space, and $g_i$ summarizes the overall information in the local view.

With the joint representation $h_i$ and global representation $g_i$, the Router combines them with each visual token's projected representation $k_{i,c}$ to compute a content relevance score between the token and the question:
\begin{equation}
\scalebox{0.82}{$\displaystyle
z_i=W_b\big[(W_qh_i)\odot(W_gg_i)\big],
\qquad
s_{i,c}^{\mathrm{content}}
=\frac{z_i^\top k_{i,c}}{\sqrt{d_h}},
$}
\label{eq:content-score}
\end{equation}
where $\odot$ denotes element-wise multiplication.

In addition to content relevance, the Router considers the spatial layout of the visual tokens. It computes a positional bias from the relative row and column offsets between tokens and adds this bias to the content relevance score:
\begin{equation}
\scalebox{0.82}{$\displaystyle
\begin{aligned}
b_{i,c}
&=\frac{1}{C_i}\sum_{j=1}^{C_i}
\big[
e_{\mathrm{row}}(\delta r_{i,jc})
+e_{\mathrm{col}}(\delta x_{i,jc})
\big],\\
s_{i,c}
&=s_{i,c}^{\mathrm{content}}+0.5\,b_{i,c},
\end{aligned}
$}
\label{eq:score}
\end{equation}
where $\delta r_{i,jc}$ and $\delta x_{i,jc}$ denote the relative row and column offsets between tokens $j$ and $c$, respectively, and $e_{\mathrm{row}}$ and $e_{\mathrm{col}}$ map the relative offsets to scalar biases.

After obtaining the combined score $s_{i,c}$, the Router converts it to a continuous weight using a sigmoid function and applies the weight to the corresponding visual token:
\begin{equation}
\scalebox{0.82}{$\displaystyle
M_{i,c}=\sigma(s_{i,c}),
\qquad
E_{i,c}=M_{i,c}\,u_{i,c},
$}
\label{eq:evidence}
\end{equation}
where $\sigma$ denotes the sigmoid function. The weighted tokens together form the visual evidence $E_i\in\mathbb R^{C_i\times d_v}$, which serves as additional visual input to the teacher.

The Router parameters comprise the matrices and positional bias functions defined above:
\begin{equation}
\scalebox{0.82}{$\displaystyle
\phi=\left\{W_u,W_q,W_g,W_b,e_{\mathrm{row}},e_{\mathrm{col}}\right\},
$}
\end{equation}
where $W_u$, $W_q$, $W_g$, and $W_b$ are learnable matrices for computing content relevance scores, and $e_{\mathrm{row}}$ and $e_{\mathrm{col}}$ are learnable positional bias functions for the row and column directions, respectively. The outer-loop objective updates these parameters to assign higher weights to visual tokens that improve the student's answer predictions.

%% file: Section/Experiments.tex
\section{Experiments}
\label{sec:experiments}

\subsection{Experimental Setup}
\label{sec:experimental-setup}

\paragraph{Datasets.}
We use Vision-OPD-6K~\citep{yuan2026vision} as the training set.
We evaluate the model's visual understanding on
V* Bench~\citep{wu2024v}, ZoomBench~\citep{pmlr-v306-wei26j},
HR-Bench 4K~\citep{wang2025divide} and HR-Bench 8K~\citep{wang2025divide},
and MME-RealWorld EN~\citep{zhang2025mme} and MME-RealWorld CN~\citep{zhang2025mme}.
These benchmarks cover local detail recognition, spatial understanding, and visual perception in real-world scenes.
We also evaluate its OOD performance on general multimodal tasks using
MMVP~\citep{tong2024eyes}, CV-Bench~\citep{tong2024cambrian},
MMStar~\citep{chen2024we}, and POPE~\citep{li2023evaluating}.
These benchmarks assess visual discrimination, spatial reasoning, multimodal understanding, and object hallucination.
In the supplementary, we provide details for each dataset.

\paragraph{Implementation Details.}
We initialize the student and teacher from Qwen3.5-9B~\citep{qwen35blog} and train on eight NVIDIA H200 GPUs.
The pretrained backbone remains frozen, while the inner loop updates the student's LoRA parameters and the outer loop optimizes the Router.
We update the teacher's LoRA parameters via EMA.
We optimize the student and Router with AdamW~\citep{loshchilov2018decoupled} at learning rates of $3\times10^{-5}$ and $1\times10^{-4}$, respectively.
We use a LoRA rank of 8, a scaling coefficient of 16, batch sizes of 8 for both loops, and two training epochs.
The supplementary provides complete training and evaluation configurations.

\paragraph{Baselines.}
We compare three groups of models.
The first comprises closed-source multimodal models, including
GPT-5.2~\citep{openai2025gpt52},
GPT-5.4~\citep{openai2026gpt54},
Gemini-3.1-Pro~\citep{google2026gemini31pro},
and Gemini-3.5-Flash~\citep{google2026gemini35flash}.
The second comprises open-source multimodal models, including
DeepEyes~\citep{zheng2026deepeyes},
Thyme~\citep{zhang2025thymethinkimages},
DeepEyesV2~\citep{hong2026deepeyesv2},
SenseNova-MARS~\citep{chng2025sensenova},
MiMo-VL-RL~\citep{yue2025mimo},
Qwen3-VL-Instruct~\citep{bai2025qwen3},
ZwZ~\citep{pmlr-v306-wei26j},
MiniCPM-V-4.5~\citep{yu2026minicpm},
GLM-4.6V~\citep{hong2025glm},
Qwen3.5~\citep{qwen35blog},
and Kimi-K2.6~\citep{kimi2026k26}.
The third comprises Vanilla Qwen3.5-9B~\citep{qwen35blog} and methods based on this backbone.
These methods include
SFT on Self-Teacher~\citep{yuan2026vision},
GRPO~\citep{shao2024deepseekmath},
DAPO~\citep{yu2026dapo},
OPSD~\citep{zhao2026self},
Vision-OPD~\citep{yuan2026vision},
Where-OPD~\citep{sirko2026opd},
$S^{2}$VOPD~\citep{li2026self},
OPD-V~\citep{bi2026opd},
VisionRL2~\citep{shi2026region},
and our proposed \methodname{} (Ours).

\paragraph{Evaluation Metrics.}
We follow the Vision-OPD~\citep{yuan2026vision} scoring protocol.
We extract answers from model outputs and perform rule-based matching against reference answers.
For unmatched answers, an independent GPT-OSS-120B~\citep{agarwal2025gpt} judge assesses their semantic equivalence to reference answers.
We compute and aggregate accuracy per dataset and report results as percentages.

\subsection{Main Results}
\label{sec:main-results}

\textbf{Our method achieves the highest average accuracy of 81.49\% across the six fine-grained visual understanding benchmarks.}
As shown in Table~\ref{tab:main-results}, we outperform the strongest baseline, VisionRL2, by 1.39 percentage points.
Across individual datasets, we achieve varying gains over the original Qwen3.5-9B on all six benchmarks.
We achieve the largest gains on ZoomBench and V* Bench, improving accuracy by 16.45 and 13.62 percentage points, respectively.
Both benchmarks assess how well models recognize small objects and local details.
We believe these larger gains stem from a closer match between the task requirements and our method design.
Specifically, in the inner loop, the Router selects key visual evidence from crops based on the question, enabling the teacher to supervise the student using details essential to the answer.
The outer loop then improves evidence selection based on student performance after updates, making subsequent teacher supervision more effective in helping the student recognize and use these details.

\textbf{Our method improves performance on tasks involving high-resolution images and real-world scenes.}
Compared with the original model, we improve accuracy by 4.13, 5.50, 3.92, and 5.10 percentage points on HR-Bench 4K, HR-Bench 8K, MME-RealWorld EN, and MME-RealWorld CN, respectively.
However, we still trail the respective best closed-source models on HR-Bench 8K, MME-RealWorld EN, and MME-RealWorld CN.
We believe this may reflect remaining capability gaps relative to the strongest closed-source models in recognizing ultra-high-resolution details and reasoning about complex scenes.
Nevertheless, \methodname{} outperforms every Qwen3.5-9B baseline in the table on all six datasets.
These results show that our method improves the model's fine-grained visual understanding while keeping the same base model.

\textbf{Effective distillation supervision outperforms model scaling.}
We further compare models of different sizes within the same family and find that Qwen3.5-397B and \methodname{} improve average accuracy over the original Qwen3.5-9B by 4.07 and 8.12 percentage points, respectively.
We believe \methodname{}  outperforms Qwen3.5-397B because these six datasets often depend on a few key visual details.
Organizing supervision around these details can more directly enhance the visual capabilities the model needs to answer questions.

\begin{table*}[t]
\centering
\caption{Ablations of \methodname{} with Qwen3.5-9B.
The upper block evaluates inner-loop visual evidence selection, and the lower block evaluates outer-loop Router optimization.
Bold and underlined values mark the best and second-best results, respectively.}
\label{tab:ablation-main}
\begingroup
\setlength{\tabcolsep}{4pt}
\renewcommand{\arraystretch}{1.13}
\fontsize{8}{10}\selectfont
\begin{tabularx}{\textwidth}{@{}l*{7}{>{\centering\arraybackslash}X}@{}}
\toprule
Method & \shortstack{V*\\Bench} & \shortstack{Zoom\\Bench} & \shortstack{HR-Bench\\4K} & \shortstack{HR-Bench\\8K} & \shortstack{MME-RW\\EN} & \shortstack{MME-RW\\CN} & Average \\
\midrule
\rowcolor{DatasetGroup}
\multicolumn{8}{c}{\textbf{Inner-Loop Visual Evidence Selection}} \\
Equal-weight OPD & 93.19 & \underline{66.15} & 88.13 & 84.75 & 74.09 & 71.15 & 79.58 \\
Similarity-weight OPD & 92.15 & 65.09 & 87.75 & 84.38 & 73.79 & 70.78 & 78.99 \\
\midrule
\rowcolor{DatasetGroup}
\multicolumn{8}{c}{\textbf{Outer-Loop Router Optimization}} \\
w/o Causal Loss & 91.62 & 64.50 & 86.88 & 84.13 & 73.19 & 70.26 & 78.43 \\
w/o CE Loss & 92.67 & 65.68 & 87.63 & \underline{85.25} & 73.91 & 71.03 & 79.36 \\
Pre-update Contrast & 92.15 & 65.21 & 87.25 & 84.00 & 73.64 & 70.56 & 78.80 \\
Joint Update & \underline{93.72} & \underline{66.15} & \underline{88.63} & 84.63 & \underline{74.21} & \underline{71.46} & \underline{79.80} \\
\midrule
\rowcolor{ExpGroup}
\textbf{\methodname{} (Ours)} & \textbf{96.34} & \textbf{68.52} & \textbf{89.88} & \textbf{86.13} & \textbf{75.32} & \textbf{72.77} & \textbf{81.49} \\
\bottomrule
\end{tabularx}
\endgroup
\end{table*}

\subsection{Ablation Study}
\label{sec:ablation}

Table~\ref{tab:ablation-main} validates visual evidence selection in inner-loop training and Router optimization in the outer loop.
\textbf{Does Router-based token weighting improve visual evidence selection?} We evaluate inner-loop visual evidence selection using two variants, Equal-weight OPD and Similarity-weight OPD. Both remove Router-based token weighting. Equal-weight OPD assigns a weight of 1 to every visual token, while Similarity-weight OPD assigns weights according to the similarity between visual tokens and the question. Both variants use the resulting weights to construct visual evidence for the teacher, and all other experimental settings remain the same as \methodname{}. Their average accuracies are 79.58\% and 78.99\%, respectively, both lower than the 81.49\% achieved by \methodname{}. Equal weighting only averages the crop information, while similarity-based weighting captures only the surface relevance between tokens and the question. Neither strategy determines which visual evidence can improve student learning. In contrast, \methodname{} optimizes Router token weights according to student performance after updates.
It therefore selects visual evidence that provides greater learning gains.

\textbf{Are both causal contrast and cross-entropy losses necessary?} We examine the two losses used for outer-loop Router optimization, with all other settings unchanged. The w/o Causal Loss variant removes the causal loss and retains only the cross-entropy loss, while the w/o CE Loss variant removes the cross-entropy loss and retains only the causal loss. Their average accuracies decrease to 78.43\% and 79.36\%, respectively. Without the causal loss, cross-entropy optimizes answer prediction in the evidence branch but cannot determine whether the selected evidence provides gains over the no-evidence condition. Without cross-entropy, the causal loss compares the relative performance of the two updated branches but lacks a direct constraint on answer prediction in the evidence branch. In contrast, \methodname{} combines both losses to optimize student answer prediction and the additional learning gains from visual evidence. These results demonstrate that both losses are necessary for effective Router optimization.

\textbf{Does causal contrast guide Router toward more useful visual evidence?} We examine the contrast baseline with Pre-update Contrast. This variant changes only the comparison student in the no-evidence branch and uses the student parameters before inner-loop optimization while keeping other settings unchanged. Its average accuracy is 78.80\%, below the 81.49\% achieved by \methodname{}. Pre-update Contrast compares the student before inner-loop optimization with the student after evidence-based inner-loop optimization. The resulting difference in answer probabilities reflects both the optimization effect and visual evidence, so it cannot isolate the additional learning effect of visual evidence. In contrast, \methodname{} performs the same inner-loop optimization under both evidence conditions and compares the probabilities that the two updated students assign to the reference answers. This comparison more directly reflects the additional learning effect of visual evidence.

\textbf{Is bilevel Router optimization better than joint updating?} We examine the update strategy with Joint Update. Joint Update optimizes the Router and student jointly through OPSD. It replaces the outer loop in \methodname{}, which optimizes the Router based on student performance after virtual updates. All other settings remain unchanged. Its average accuracy is 79.80\%, below the 81.49\% achieved by \methodname{}. This shows that OPSD can make the Router produce evidence that supports distribution matching, but it cannot directly evaluate how this evidence affects subsequent student learning. In contrast, \methodname{} compares student performance after virtual updates in the outer loop. It then optimizes the Router according to this performance. These results validate the effectiveness of alternating student and Router updates across the inner and outer loops.

\begin{table*}[!t]
\centering
\caption{Accuracy (\%) on four OOD general multimodal benchmarks.
Bold and underlined values mark the best and second-best results.
Light-blue cells denote our reproduced results, and the blue row denotes our method,
and all other results come from the respective papers.}
\label{tab:transfer-results}
\begingroup
\setlength{\tabcolsep}{5pt}
\renewcommand{\arraystretch}{1.18}
\fontsize{8}{10}\selectfont
\begin{tabularx}{\textwidth}{@{}ll*{5}{>{\centering\arraybackslash}X}@{}}
\toprule
Base Model & Method & MMVP & CV-Bench & MMStar & POPE & Average \\
\midrule
\multirow{11}{*}{Qwen3.5-9B}
& Vanilla~\citep{qwen35blog} & 83.33 & 88.29 & 83.07 & 88.88 & 85.89 \\
& SFT on Self-Teacher~\citep{yuan2026vision} & 80.67 & 87.97 & 73.33 & 87.47 & 82.36 \\
& GRPO~\citep{shao2024deepseekmath} & 81.67 & 87.78 & 73.40 & 87.78 & 82.66 \\
& DAPO~\citep{yu2026dapo} & 79.33 & 87.30 & 75.67 & 87.54 & 82.46 \\
& OPSD~\citep{zhao2026self} & 80.67 & 87.45 & 79.13 & 87.48 & 83.68 \\
& Vision-OPD~\citep{yuan2026vision} & 83.67 & \underline{88.40} & \underline{83.20} & 89.13 & \underline{86.10} \\
& Where-OPD~\citep{sirko2026opd} & \cellcolor{ExpRepro}83.00 & \cellcolor{ExpRepro}87.33 & \cellcolor{ExpRepro}74.60 & \cellcolor{ExpRepro}89.83 & \cellcolor{ExpRepro}83.69 \\
& $S^{2}$VOPD~\citep{li2026self} & \cellcolor{ExpRepro}83.67 & \cellcolor{ExpRepro}88.30 & \cellcolor{ExpRepro}75.47 & \cellcolor{ExpRepro}\underline{89.84} & \cellcolor{ExpRepro}84.32 \\
& VisionRL2~\citep{shi2026region} & \cellcolor{ExpRepro}\underline{88.00} & \cellcolor{ExpRepro}88.03 & \cellcolor{ExpRepro}77.93 & \cellcolor{ExpRepro}89.41 & \cellcolor{ExpRepro}85.84 \\
& OPD-V~\citep{bi2026opd} & \cellcolor{ExpRepro}79.67 & \cellcolor{ExpRepro}85.37 & \cellcolor{ExpRepro}73.27 & \cellcolor{ExpRepro}89.53 & \cellcolor{ExpRepro}81.96 \\
\addlinespace[1.5pt]
\rowcolor{ExpGroup}
& \textbf{\methodname{} (Ours)} & \textbf{88.67} & \textbf{89.84} & \textbf{84.60} & \textbf{90.53} & \textbf{88.41} \\
\bottomrule
\end{tabularx}
\endgroup
\end{table*}

\subsection{Further Analysis}
\label{sec:router-split-ablation}

\begin{figure}[t]
    \centering
    \includegraphics[width=0.47\textwidth]{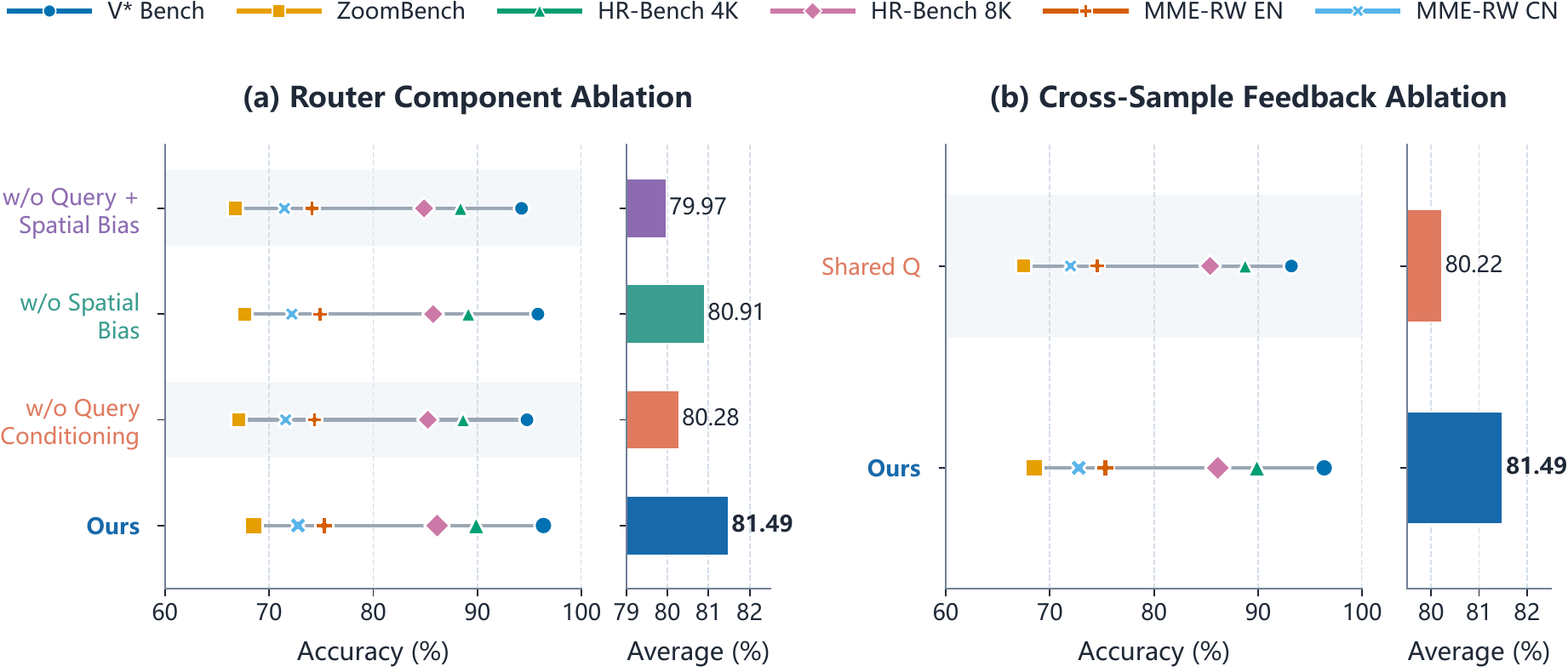}
    \caption{Ablation of Router components and cross-sample feedback across six visual understanding benchmarks.}
    \label{fig:router-cross-sample-ablation}
\end{figure}

\textbf{Effect of Router Components.} We evaluate three ablation variants. w/o Query Conditioning and w/o Spatial Bias remove question conditioning and spatial bias, respectively. w/o Query + Spatial Bias removes both components. As shown in Figure~\ref{fig:router-cross-sample-ablation}(a), their average accuracies across six datasets decrease to 80.28\%, 80.91\%, and 79.97\%, respectively. All three are below the full method's 81.49\%. These results show that both components contribute to visual evidence selection. Combining them further improves the effectiveness of the visual evidence provided to the teacher.

\textbf{Effect of Cross-Sample Feedback.} As shown in Figure~\ref{fig:router-cross-sample-ablation}(b), Shared Q uses the same batch for the inner and outer loops. Its average accuracy across six datasets is 80.22\%, which is 1.27 percentage points below the full method. When both loops share a batch, Router receives feedback from the student's predictions on the samples used for the current update. We suggest this may cause evidence selection to overfit these samples. In contrast, our method uses a different batch in the outer loop, helping Router learn a more generalizable visual evidence selection strategy.

\subsection{Out-of-Distribution Evaluation}
\label{sec:transfer-results}

We evaluate the model's out-of-distribution (OOD) performance on general multimodal tasks using MMVP, CV-Bench, MMStar, and POPE.
As shown in Table~\ref{tab:transfer-results},
\methodname{} achieves the highest accuracy on all four tasks.
Further analysis shows that, except for Vision-OPD,
all other baselines achieve lower average accuracy on the transfer tasks than the original Qwen3.5-9B.
This suggests that improving fine-grained visual abilities may reduce general multimodal capabilities.
In contrast, \methodname{} improves both fine-grained visual perception and general multimodal understanding and reasoning.
We attribute this transfer ability mainly to the cross-sample feedback introduced by the outer loop.
The outer loop compares student performance with and without visual evidence on batches whose questions differ from those in the inner loop.
It then uses these results to optimize the Router.
This cross-sample feedback reduces the Router's overfitting to inner-loop samples,
thereby helping the model transfer its learned fine-grained visual abilities to general multimodal tasks.

%% file: Section/Conclusion.tex
\section{Conclusion}
\label{sec:conclusion}

We propose \methodname{}, a visual on-policy self-distillation method based on bilevel optimization.
In the inner loop, Router weights visual tokens from local views according to the question to construct privileged visual evidence for the teacher.
The student is then updated through on-policy self-distillation.
The outer loop compares the probabilities of correct answers after virtual student updates under teacher supervision with and without additional visual evidence.
This comparison evaluates the learning gains from visual evidence and guides Router optimization.
Experiments show that our method improves visual understanding and out-of-distribution (OOD) generalization in multimodal large language models.
Ablation studies further confirm that each core component contributes to performance.
Overall, \methodname{} introduces a new paradigm for selecting visual evidence.
By selecting visual information that truly helps the student answer correctly, it enables more effective teacher supervision for visual understanding tasks.

%% file: Section/Appendix.tex
\clearpage
\setcounter{page}{1}
\maketitlesupplementary
\appendix
\raggedbottom
\makeatletter
\setlength{\@dblfptop}{0pt}
\setlength{\@dblfpsep}{14pt plus 2pt minus 2pt}
\setlength{\@dblfpbot}{0pt plus 1fil}
\makeatother
\providecolor{DatasetGroup}{RGB}{239,233,245}

\section{Experimental Details}
\label{sec:experimental-details}

\subsection{Dataset Details}
\label{sec:dataset-details}

Table~\ref{tab:dataset-overview} summarizes training and evaluation datasets.
We train on Vision-OPD-6K~\citep{yuan2026vision}, containing 6,241 samples with original images, local crops, and question-answer pairs.
Evaluation covers fine-grained visual understanding and out-of-distribution (OOD) generalization.
We assess fine-grained visual understanding on V* Bench~\citep{wu2024v}, ZoomBench~\citep{pmlr-v306-wei26j}, HR-Bench 4K~\citep{wang2025divide}, HR-Bench 8K~\citep{wang2025divide}, and MME-RealWorld EN and CN~\citep{zhang2025mme}.
These benchmarks cover local detail recognition, spatial relationship understanding, and visual perception and reasoning in complex real-world scenes.
We evaluate OOD generalization on MMVP~\citep{tong2024eyes}, CV-Bench~\citep{tong2024cambrian}, MMStar~\citep{chen2024we}, and POPE~\citep{li2023evaluating}.
These benchmarks assess visual discrimination, 2D and 3D scene understanding, multimodal reasoning, and object hallucination.
The ten datasets provide 45,600 evaluation samples for assessing visual understanding and OOD generalization to general multimodal tasks.

\subsection{Implementation Details}
\label{sec:implementation-details}

Table~\ref{tab:implementation-details} summarizes the training and evaluation settings.
We initialize the student and teacher from Qwen3.5-9B~\citep{qwen35blog} and train on eight NVIDIA H200 GPUs.
Pretrained backbone parameters remain frozen throughout the training process.
The inner loop updates the student's LoRA parameters, while the outer loop optimizes Router.
We update the teacher's LoRA parameters via EMA.
We set the LoRA rank to 8, its scaling coefficient to 16, and Router's hidden dimension to 512.
The student and Router use AdamW~\citep{loshchilov2018decoupled}, with learning rates of $3\times10^{-5}$ and $1\times10^{-4}$, respectively.
The inner and outer loops each use a batch size of 8.
Training runs for two epochs, with an EMA coefficient of 0.05.
During evaluation, only the student model receives the original image and question.
We use vLLM for inference, disable thinking mode, and set the generation temperature to 0.
The maximum output length is 4,096 tokens.

\section{Additional Ablation Studies}
\label{sec:additional-ablations}

\subsection{Visual Evidence Sources}
\label{sec:evidence-source-ablation}

We compare three visual evidence sources, with all variants retaining the original image as teacher input.
Original + Original Evidence constructs additional evidence from the original image.
Original + Original Evidence + Crop Evidence constructs evidence from both the original image and local crops.
Original + Crop Evidence (\methodname{}) constructs evidence only from local crops.
As shown in Table~\ref{tab:evidence-source-ablation}, Original + Original Evidence + Crop Evidence outperforms Original + Original Evidence.
This indicates that local details from crops improve teacher supervision and thus student performance.
However, it performs slightly worse than Original + Crop Evidence, indicating that adding original-image evidence to crop evidence provides no further gains.
This may be because original-image evidence overlaps with the teacher's existing input and introduces redundant information.
Such redundancy may distract the teacher from question-relevant local details, weakening supervision and reducing student performance.

\subsection{Distillation Divergence}
\label{sec:ablation-divergence}

To assess the effect of the distillation loss, we compare Forward KL, Reverse KL, and JSD in the inner loop.
The teacher update strategy, outer-loop objective, and other training settings remain unchanged.
Forward KL measures divergence from the teacher distribution to the student distribution, while Reverse KL reverses this direction.
JSD measures the discrepancy between teacher and student predictive distributions symmetrically.
As shown in Table~\ref{tab:ablation-divergence}, Forward KL and Reverse KL achieve average accuracies of 80.33\% and 80.95\%, respectively, both below JSD's 81.49\%.
JSD achieves the best results on all six benchmarks.
We suggest that additional visual evidence may cause teacher predictions to differ substantially from student predictions.
When one assigns a high probability to a token and the other a low probability, a directional KL divergence may produce an excessive loss.
This may cause training to focus excessively on these prediction disagreements.
JSD uses the equal-weight mixture of teacher and student distributions as a reference, limiting the influence of such disagreements on the loss.
This may help the student learn more stably from the teacher's visual supervision.

\subsection{Hyperparameter Selection}
\label{sec:hyperparameter-selection}

To select hyperparameters, we randomly sample 10\% of the training set and train for one epoch.
We sample 1,000 examples from the remaining 90\% as the validation set.
We jointly search the student learning rate, EMA coefficient, and Router learning rate.
For each configuration, we conduct five scoring rounds with gpt-oss-120B~\citep{agarwal2025gpt} and report the mean and standard deviation of validation accuracy.
As shown in Table~\ref{tab:hyperparameter-selection}, the highest accuracy in the current results is $88.52\%\pm0.13\%$.
This configuration uses a student learning rate of $3\times10^{-5}$, an EMA coefficient of $0.05$, and a Router learning rate of $1\times10^{-4}$.
Lower or higher student learning rates reduce performance.
This may reflect insufficient updates within the limited training budget or overly large updates that compromise existing capabilities, respectively.
Increasing the Router learning rate provides no further gains.
A larger rate may change visual evidence weights too rapidly, making teacher supervision less stable.
For teacher updates, a fixed initial teacher cannot adapt its supervision as the student learns.
Directly copying student parameters may transfer training fluctuations to the teacher.
A moderate EMA coefficient may balance teacher adaptation and supervision stability.

\begin{table*}[!tp]
\centering
\caption{Overview of training and evaluation datasets.
Counts indicate the number of training or evaluation samples used in this study.}
\label{tab:dataset-overview}
\begingroup
\setlength{\tabcolsep}{6pt}
\renewcommand{\arraystretch}{1.18}
\fontsize{8}{10}\selectfont
\begin{tabularx}{\textwidth}{
@{}l
>{\raggedleft\arraybackslash}p{1.4cm}
>{\raggedright\arraybackslash}X@{}
}
\toprule
Dataset & Count & Description \\
\midrule

\rowcolor{DatasetGroup}
\multicolumn{3}{c}{\textbf{Training Data}} \\
Vision-OPD-6K~\citep{yuan2026vision} & 6,241 &
Provides original images, local crops, and question-answer pairs for training models in fine-grained visual understanding. \\

\midrule
\rowcolor{DatasetGroup}
\multicolumn{3}{c}{\textbf{Fine-Grained Visual Understanding Evaluation}} \\
V* Bench~\citep{wu2024v} & 191 &
Evaluates detail localization and understanding through attribute recognition and spatial relationship questions on high-resolution images. \\
ZoomBench~\citep{pmlr-v306-wei26j} & 845 &
Evaluates local detail recognition through visual questions spanning six fine-grained perception tasks. \\
HR-Bench 4K~\citep{wang2025divide} & 800 &
Evaluates fine-grained single-instance and cross-instance perception on 4K images. \\
HR-Bench 8K~\citep{wang2025divide} & 800 &
Evaluates fine-grained single-instance and cross-instance perception on 8K images. \\
MME-RealWorld EN~\citep{zhang2025mme} & 23,609 &
Evaluates perception and reasoning through English questions covering real-world scenarios such as OCR, remote sensing, charts, surveillance, and autonomous driving. \\
MME-RealWorld CN~\citep{zhang2025mme} & 5,917 &
Evaluates visual perception and reasoning using manually annotated question-answer pairs constructed for real-world Chinese scenarios. \\

\midrule
\rowcolor{DatasetGroup}
\multicolumn{3}{c}{\textbf{General Multimodal Transfer Evaluation}} \\
MMVP~\citep{tong2024eyes} & 300 &
Evaluates models' ability to distinguish key visual differences using image pairs with distinct visual content but similar CLIP representations. \\
CV-Bench~\citep{tong2024cambrian} & 2,638 &
Evaluates 2D and 3D visual understanding through questions about spatial relationships, object counting, depth order, and relative distance. \\
MMStar~\citep{chen2024we} & 1,500 &
Evaluates six categories of multimodal perception and reasoning using manually selected questions that require visual information. \\
POPE~\citep{li2023evaluating} & 9,000 &
Evaluates object hallucination through yes-or-no questions about whether specified objects appear in an image. \\

\midrule
\textbf{Evaluation Total} & \textbf{45,600} &
Six fine-grained visual understanding benchmarks and four general multimodal transfer benchmarks. \\
\bottomrule
\end{tabularx}
\endgroup
\end{table*}

\begin{table*}[!tp]
\centering
\caption{Implementation settings for model training and evaluation.}
\label{tab:implementation-details}
\begingroup
\setlength{\tabcolsep}{6pt}
\renewcommand{\arraystretch}{1.18}
\fontsize{8}{10}\selectfont
\begin{tabularx}{\textwidth}{
@{}p{5cm}
>{\raggedright\arraybackslash}X@{}
}
\toprule
Setting & Value \\
\midrule

\rowcolor{DatasetGroup}
\multicolumn{2}{c}{\textbf{Runtime Environment}} \\
Training hardware & $8\times$ NVIDIA H200 GPUs \\
Python & 3.12 \\
PyTorch & 2.11.0+cu129 \\
Transformers & 5.13.0 \\
PEFT & 0.18.0 \\

\midrule
\rowcolor{DatasetGroup}
\multicolumn{2}{c}{\textbf{Model Configuration and Parameter Updates}} \\
Student and teacher initialization & Original Qwen3.5-9B~\citep{qwen35blog} checkpoint \\
Student fine-tuning & LoRA with frozen pretrained backbone parameters \\
LoRA rank & 8 \\
LoRA scaling coefficient $\alpha$ & 16 \\
Router architecture & Multiple linear layers with a hidden dimension of 512 \\
Inner-loop updates & Student LoRA parameters \\
Outer-loop updates & Router parameters \\
Teacher updates & EMA of the student's LoRA parameters \\

\midrule
\rowcolor{DatasetGroup}
\multicolumn{2}{c}{\textbf{Training Configuration}} \\
Inner-loop batch size & 8 \\
Outer-loop batch size & 8 \\
Student and Router optimizer & AdamW~\citep{loshchilov2018decoupled} \\
Student learning rate & $3\times10^{-5}$ \\
Router learning rate & $1\times10^{-4}$ \\
EMA update coefficient & 0.05 \\
Training epochs & 2 \\
Random seed & 42 \\
Maximum student input length & 4,608 tokens \\
Maximum teacher input length & 6,144 tokens \\
Maximum training response length & 128 tokens \\

\midrule
\rowcolor{DatasetGroup}
\multicolumn{2}{c}{\textbf{Evaluation Configuration}} \\
Evaluation model & Student model \\
Model inputs & Original image and question \\
Inference engine & vLLM \\
Thinking mode & Disabled \\
Generation temperature & 0 \\
Maximum output length & 4,096 tokens \\

\bottomrule
\end{tabularx}
\endgroup
\end{table*}

\begin{table*}[!tp]
\centering
\caption{Visual evidence sources with Qwen3.5-9B. Results report accuracy (\%) on six benchmarks, and Average denotes their arithmetic mean. Bold and underlined values mark the best and second-best results. All variants use the same inner and outer loops.}
\label{tab:evidence-source-ablation}
\begingroup
\setlength{\tabcolsep}{4pt}
\renewcommand{\arraystretch}{1.13}
\fontsize{8}{10}\selectfont
\begin{tabularx}{\textwidth}{@{}l*{7}{>{\centering\arraybackslash}X}@{}}
\toprule
Method & \shortstack{V*\\Bench} & \shortstack{Zoom\\Bench} & \shortstack{HR-Bench\\4K} & \shortstack{HR-Bench\\8K} & \shortstack{MME-RW\\EN} & \shortstack{MME-RW\\CN} & Average \\
\midrule
\shortstack{Original + Original\\Evidence} & 93.19 & 65.33 & 87.13 & 84.63 & 73.70 & 70.98 & 79.16 \\
\shortstack{Original + Original Evidence\\+ Crop Evidence} & \underline{95.81} & \underline{68.28} & \underline{89.38} & \underline{85.38} & \underline{74.97} & \underline{72.49} & \underline{81.05} \\
\rowcolor{ExpGroup}
\shortstack{Original + Crop Evidence\\(\methodname{})} & \textbf{96.34} & \textbf{68.52} & \textbf{89.88} & \textbf{86.13} & \textbf{75.32} & \textbf{72.77} & \textbf{81.49} \\
\bottomrule
\end{tabularx}
\endgroup
\end{table*}

\begin{table*}[!tp]
\centering
\caption{Inner-loop distillation losses with Qwen3.5-9B. Results report accuracy (\%) on six benchmarks, and Average denotes their arithmetic mean. Bold and underlined values mark the best and second-best results. All losses use the full output vocabulary.}
\label{tab:ablation-divergence}
\begingroup
\setlength{\tabcolsep}{4pt}
\renewcommand{\arraystretch}{1.13}
\fontsize{8}{10}\selectfont
\begin{tabularx}{\textwidth}{@{}l*{7}{>{\centering\arraybackslash}X}@{}}
\toprule
Method & \shortstack{V*\\Bench} & \shortstack{Zoom\\Bench} & \shortstack{HR-Bench\\4K} & \shortstack{HR-Bench\\8K} & \shortstack{MME-RW\\EN} & \shortstack{MME-RW\\CN} & Average \\
\midrule
Forward KL & 94.24 & 66.98 & 88.50 & 85.38 & 74.71 & 72.18 & 80.33 \\
Reverse KL & \underline{95.29} & \underline{67.69} & \underline{89.25} & \underline{86.00} & \underline{75.03} & \underline{72.45} & \underline{80.95} \\
\midrule
\rowcolor{ExpGroup}
\textbf{JSD (Ours)} & \textbf{96.34} & \textbf{68.52} & \textbf{89.88} & \textbf{86.13} & \textbf{75.32} & \textbf{72.77} & \textbf{81.49} \\
\bottomrule
\end{tabularx}
\endgroup
\end{table*}

\begin{table*}[!tp]
\centering
\caption{Joint hyperparameter selection with Qwen3.5-9B. All values are validation accuracies (\%, mean $\pm$ standard deviation over five scoring rounds). Blue and bold mark the best configuration; underlining marks the second-best result.}
\label{tab:hyperparameter-selection}
\begingroup
\setlength{\tabcolsep}{4pt}
\renewcommand{\arraystretch}{1.13}
\fontsize{8}{10}\selectfont
\begin{tabularx}{\textwidth}{@{}cc*{5}{>{\centering\arraybackslash}X}@{}}
\toprule
\multirow{2}{*}{\shortstack{Student\\Learning Rate}} &
\multirow{2}{*}{\shortstack{EMA\\Coefficient $\tau$}} &
\multicolumn{5}{c}{Router Learning Rate} \\
\cmidrule(lr){3-7}
 & & $1\times10^{-4}$ & $2\times10^{-4}$ & $3\times10^{-4}$ & $4\times10^{-4}$ & $5\times10^{-4}$ \\
\midrule
\multirow{5}{*}{$1\times10^{-5}$} & $0$ & $84.56 \pm 0.26$ & $84.30 \pm 0.27$ & $83.82 \pm 0.40$ & $83.16 \pm 0.48$ & $82.56 \pm 0.42$ \\
 & $0.01$ & $86.14 \pm 0.24$ & $85.84 \pm 0.24$ & $85.34 \pm 0.34$ & $84.72 \pm 0.37$ & $84.14 \pm 0.40$ \\
 & $0.05$ & $86.74 \pm 0.24$ & $86.44 \pm 0.24$ & $85.94 \pm 0.34$ & $85.28 \pm 0.42$ & $84.68 \pm 0.35$ \\
 & $0.1$ & $86.26 \pm 0.34$ & $85.96 \pm 0.34$ & $85.46 \pm 0.43$ & $84.84 \pm 0.47$ & $84.24 \pm 0.46$ \\
 & $1$ & $1.48 \pm 0.16$ & $1.48 \pm 0.16$ & $1.46 \pm 0.13$ & $1.42 \pm 0.15$ & $1.38 \pm 0.16$ \\
\midrule
\multirow{5}{*}{$2\times10^{-5}$} & $0$ & $85.64 \pm 0.18$ & $85.34 \pm 0.18$ & $84.84 \pm 0.24$ & $84.26 \pm 0.26$ & $83.64 \pm 0.30$ \\
 & $0.01$ & $87.26 \pm 0.11$ & $86.96 \pm 0.11$ & $86.46 \pm 0.17$ & $85.80 \pm 0.22$ & $85.16 \pm 0.23$ \\
 & $0.05$ & $87.86 \pm 0.11$ & $87.56 \pm 0.11$ & $87.06 \pm 0.17$ & $86.40 \pm 0.22$ & $85.76 \pm 0.23$ \\
 & $0.1$ & $87.38 \pm 0.13$ & $87.08 \pm 0.13$ & $86.58 \pm 0.22$ & $85.92 \pm 0.31$ & $85.28 \pm 0.28$ \\
 & $1$ & $1.48 \pm 0.16$ & $1.48 \pm 0.16$ & $1.48 \pm 0.16$ & $1.48 \pm 0.16$ & $1.46 \pm 0.13$ \\
\midrule
\multirow{5}{*}{$3\times10^{-5}$} & $0$ & $86.30 \pm 0.16$ & $86.00 \pm 0.16$ & $85.50 \pm 0.20$ & $84.84 \pm 0.23$ & $84.26 \pm 0.22$ \\
 & $0.01$ & $87.92 \pm 0.13$ & $87.62 \pm 0.13$ & $87.12 \pm 0.15$ & $86.46 \pm 0.17$ & $85.82 \pm 0.19$ \\
 & $0.05$ & \cellcolor{ExpGroup}\textbf{88.52 $\pm$ 0.13} & $\underline{88.22 \pm 0.13}$ & $87.72 \pm 0.15$ & $87.06 \pm 0.17$ & $86.42 \pm 0.19$ \\
 & $0.1$ & $88.04 \pm 0.11$ & $87.74 \pm 0.11$ & $87.24 \pm 0.18$ & $86.58 \pm 0.26$ & $85.94 \pm 0.23$ \\
 & $1$ & $1.48 \pm 0.16$ & $1.48 \pm 0.16$ & $1.48 \pm 0.16$ & $1.48 \pm 0.16$ & $1.48 \pm 0.16$ \\
\midrule
\multirow{5}{*}{$4\times10^{-5}$} & $0$ & $85.96 \pm 0.26$ & $85.66 \pm 0.26$ & $85.16 \pm 0.35$ & $84.54 \pm 0.38$ & $83.94 \pm 0.38$ \\
 & $0.01$ & $87.58 \pm 0.19$ & $87.28 \pm 0.19$ & $86.78 \pm 0.29$ & $86.12 \pm 0.37$ & $85.48 \pm 0.35$ \\
 & $0.05$ & $88.18 \pm 0.19$ & $87.88 \pm 0.19$ & $87.38 \pm 0.29$ & $86.72 \pm 0.37$ & $86.08 \pm 0.35$ \\
 & $0.1$ & $87.70 \pm 0.28$ & $87.40 \pm 0.28$ & $86.90 \pm 0.37$ & $86.24 \pm 0.47$ & $85.60 \pm 0.43$ \\
 & $1$ & $1.48 \pm 0.16$ & $1.48 \pm 0.16$ & $1.48 \pm 0.16$ & $1.48 \pm 0.16$ & $1.46 \pm 0.13$ \\
\midrule
\multirow{5}{*}{$5\times10^{-5}$} & $0$ & $85.02 \pm 0.22$ & $84.72 \pm 0.22$ & $84.32 \pm 0.29$ & $83.66 \pm 0.35$ & $83.02 \pm 0.36$ \\
 & $0.01$ & $86.64 \pm 0.15$ & $86.34 \pm 0.15$ & $85.84 \pm 0.23$ & $85.18 \pm 0.29$ & $84.60 \pm 0.24$ \\
 & $0.05$ & $87.24 \pm 0.15$ & $86.94 \pm 0.15$ & $86.44 \pm 0.23$ & $85.78 \pm 0.29$ & $85.14 \pm 0.29$ \\
 & $0.1$ & $86.76 \pm 0.19$ & $86.46 \pm 0.19$ & $85.96 \pm 0.29$ & $85.32 \pm 0.35$ & $84.70 \pm 0.29$ \\
 & $1$ & $1.48 \pm 0.16$ & $1.48 \pm 0.16$ & $1.48 \pm 0.16$ & $1.46 \pm 0.13$ & $1.40 \pm 0.16$ \\
\bottomrule
\end{tabularx}
\endgroup
\end{table*}

\begingroup
\setlength{\dbltextfloatsep}{8pt}

\definecolor{QCInk}{HTML}{26354A}
\definecolor{QCMuted}{HTML}{657386}
\definecolor{QCBorder}{HTML}{B4BFCD}
\definecolor{QCRule}{HTML}{DCE3EB}
\definecolor{QCBlue}{HTML}{E7EFF9}
\definecolor{QCPurple}{HTML}{EEE8F6}
\definecolor{QCGreen}{HTML}{237B5A}
\definecolor{QCRed}{HTML}{B65055}

\newcommand{\qcCheck}{%
  \tikz[baseline=-0.55ex,x=1mm,y=1mm]{%
    \fill[QCGreen] (0,0) circle[radius=1.35];
    \draw[white,line width=0.45pt,line cap=round,line join=round]
      (-0.65,-0.02)--(-0.18,-0.47)--(0.70,0.53);
  }%
}
\newcommand{\qcCross}{%
  \tikz[baseline=-0.55ex,x=1mm,y=1mm]{%
    \fill[QCRed] (0,0) circle[radius=1.35];
    \draw[white,line width=0.45pt,line cap=round]
      (-0.47,-0.47)--(0.47,0.47)
      (-0.47,0.47)--(0.47,-0.47);
  }%
}
\newcommand{\qcBadge}[3]{%
  \tcbox[on line,colback=#1!8!white,colframe=#1!8!white,
    boxrule=0pt,arc=1.1mm,boxsep=0pt,
    left=1.3mm,right=1.3mm,top=0.8mm,bottom=0.8mm]{%
    #2\hspace{1.1mm}{\color{#1}\sffamily\bfseries\fontsize{8}{9}\selectfont #3}%
  }%
}

\newcommand{\qcImage}[2]{%
  \begin{tikzpicture}
    \path[use as bounding box] (0,0) rectangle (\linewidth,0.625\linewidth);
    \begin{scope}
      \clip[rounded corners=1mm] (0,0) rectangle (\linewidth,0.625\linewidth);
      \node[anchor=north west,inner sep=0pt,outer sep=0pt]
        at (0,\dimexpr0.625\linewidth+#2\linewidth\relax)
        {\includegraphics[width=\linewidth]{#1}};
    \end{scope}
  \end{tikzpicture}%
}
\newcommand{\qcQuestion}[2]{%
  \par\vspace{2mm}
  \begin{minipage}[t][24mm][t]{\linewidth}
    \vspace{0pt}
    {\color{QCMuted}\sffamily\bfseries\fontsize{7.3}{9}\selectfont QUESTION}\par
    \vspace{0.5mm}
    {\color{QCInk}\bfseries #1}\par
    \vspace{1mm}
    {\color{QCMuted}Reference\quad\textbf{#2}}\par
  \end{minipage}\par
}
\newcommand{\qcAnswer}[5]{%
  \begin{minipage}[t]{\linewidth}
    \vspace{0pt}
    \noindent{\sffamily\bfseries #1}\hfill\qcBadge{#2}{#3}{#4}\par
    \vspace{0.6mm}
    {\raggedright\fontsize{7.8}{9.7}\selectfont #5\par}
    \vspace{0.8mm}
    {\color{QCRule}\hrule height 0.35pt}
  \end{minipage}\par\vspace{0.5mm}
}

\tcbset{qccard/.style={
  enhanced,colback=white,colframe=QCBorder,coltitle=QCInk,
  fonttitle=\sffamily\bfseries\fontsize{9.5}{11.5}\selectfont,
  fontupper=\fontsize{9}{11.5}\selectfont,
  boxrule=0.55pt,arc=2mm,boxsep=0pt,
  left=2.6mm,right=2.6mm,top=2.6mm,bottom=1.2mm,
  toptitle=1.8mm,bottomtitle=1.8mm,
  before skip=0pt,after skip=0pt
}}

\twocolumn[{%
\begin{minipage}{\textwidth}
\nolinenumbers
\section{Case Studies}
\label{sec:qualitative-analysis}

\captionsetup{type=figure,hypcap=false}
\centering
\begin{minipage}[t]{0.487\textwidth}
\vspace{0pt}
\begin{tcolorbox}[qccard,colbacktitle=QCBlue,
  title={Case 1.\enspace Spatial reference\quad\normalfont\scriptsize HR-Bench 4K}]
\qcImage{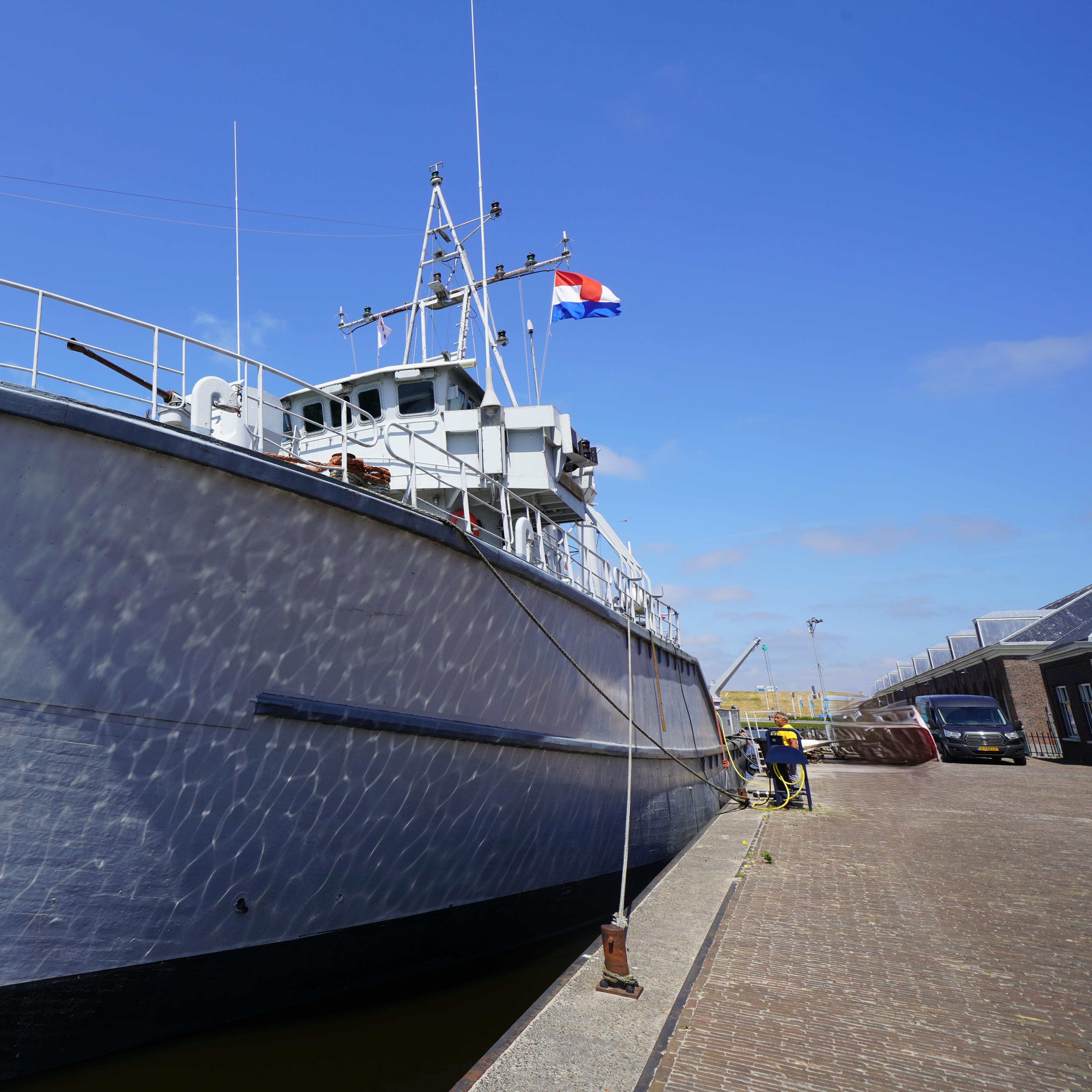}{0.17}
\qcQuestion
  {What is the position of the person relative to the car?\\
   (A) Behind the car\quad (B) On the right\\
   (C) Top left\quad (D) Bottom right}
  {C\quad Top left}

\qcAnswer{\methodname{}}{QCGreen}{\qcCheck}{C\quad Top left}
  {The car is on the right side of the scene, while the person stands to its left and slightly higher.
   The question asks for the person's position relative to the car, rather than the person's global position in the image.
   Using the car as the reference therefore gives top left, so I choose C.}
\qcAnswer{Vision-OPD~\citep{yuan2026vision}}{QCRed}{\qcCross}{D\quad Bottom right}
  {The person is to the left of the car and slightly in front of it, but the options do not contain left.
   I reject behind, on the right, and top left under a global-image interpretation.
   I then use the person's lower-right position in the whole image and choose D.}
\qcAnswer{Baseline}{QCRed}{\qcCross}{B\quad On the right}
  {The person appears on the viewer's left of the car, and none of the options states left.
   I then reason from the car's orientation and treat the viewer's left as the car's right side.
   I therefore choose B.}
\end{tcolorbox}
\end{minipage}\hfill%
\begin{minipage}[t]{0.487\textwidth}
\vspace{0pt}
\begin{tcolorbox}[qccard,colbacktitle=QCPurple,
  title={Case 2.\enspace Dense character counting\quad\normalfont\scriptsize MME-RealWorld}]
\qcImage{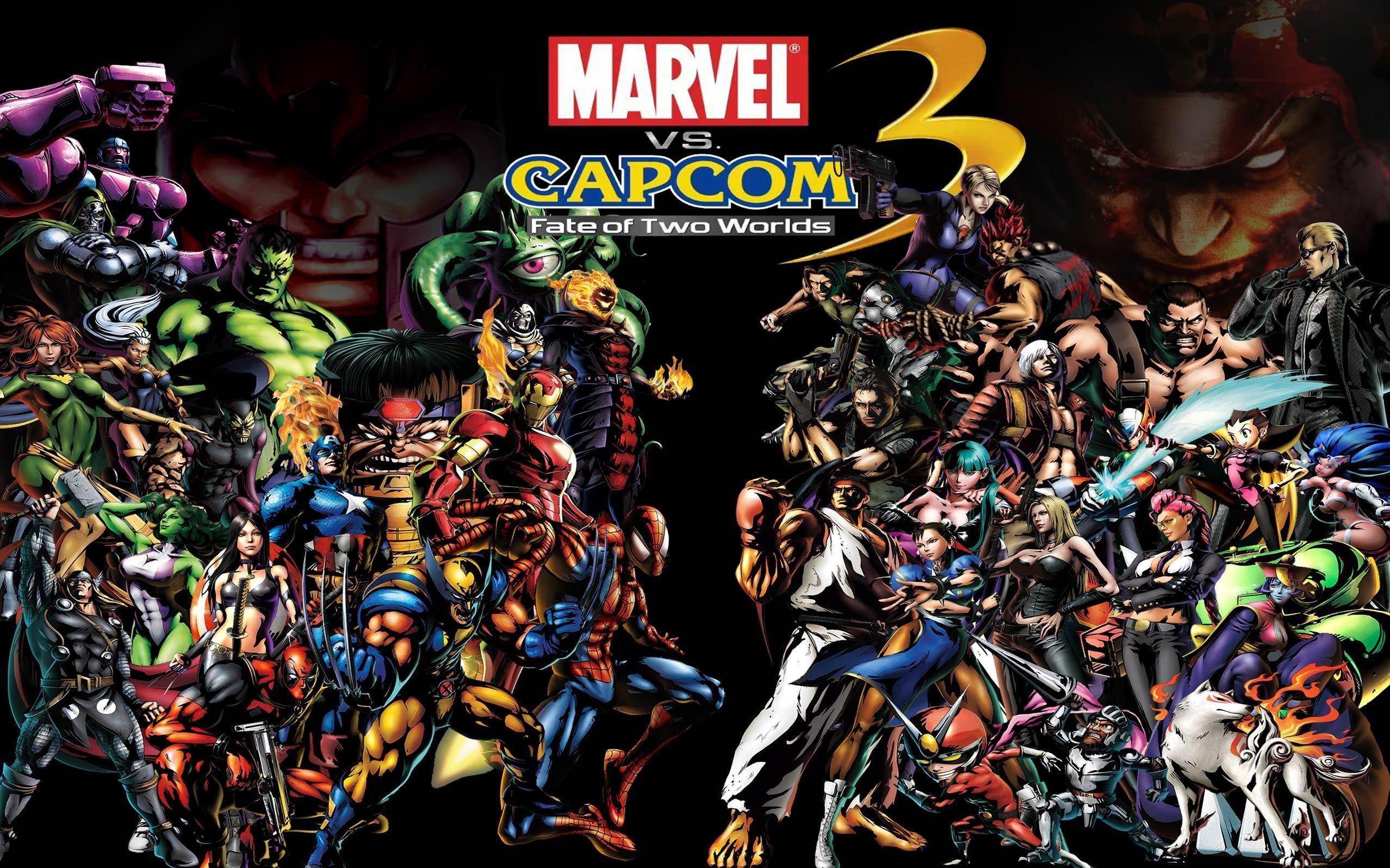}{0}
\qcQuestion
  {How many characters are there on the left?\\
   (A) 15\quad (B) 16\quad (C) 17\\
   (D) 18\quad (E) The image does not feature the related information}
  {D\quad 18 characters}

\qcAnswer{\methodname{}}{QCGreen}{\qcCheck}{D\quad 18}
  {I restrict the count to the left Marvel panel and scan it from top to bottom and left to right.
   The list includes Abyss, Magneto, Doctor Doom, Hulk, She-Hulk, Mystique, Loki, Scarlet Witch, Black Widow, Deadpool, Captain America, Iron Man, Spider-Man, Wolverine, Ghost Rider, Sabretooth, Doctor Strange, and Thor.
   Including the partially visible Abyss gives 18 characters, so I choose D.}
\qcAnswer{Vision-OPD~\citep{yuan2026vision}}{QCRed}{\qcCross}{B\quad 16}
  {I list the figures on the Marvel side and compare them with the game roster.
   My final list contains Ares, Magneto, Hulk, She-Hulk, Captain America, Wolverine, Spider-Man, Iron Man, Deadpool, Black Widow, Thor, Doctor Doom, Ghost Rider, Mystique, Loki, and Namor.
   This gives 16 characters, so I choose B.}
\qcAnswer{Baseline}{QCRed}{\qcCross}{C\quad 17}
  {I count the left-side figures and include the partially visible characters.
   My list contains Magneto, Green Goblin, Hulk, She-Hulk, Captain America, Wolverine, Iron Man, Spider-Man, Deadpool, Black Widow, Thor, Doctor Doom, Ghost Rider, Sabretooth, Loki, Namor, and Abyss.
   I obtain 17 characters and choose C.}
\end{tcolorbox}
\end{minipage}

\caption{Examples of spatial reasoning and dense character counting.
Model responses are condensed by removing only repeated self-corrections.
The remaining text preserves each model's main visual reasoning and final answer.}
\label{fig:qualitative-cases}

\end{minipage}
\vspace{0pt}
}]

\begingroup\fontsize{9}{10.5}\selectfont
\noindent\textbf{Case analysis.}
The figure~\ref{fig:qualitative-cases} presents two cases that require precise localization of visual information.
The first case asks for the person's position relative to the car.
The boat and dock occupy most of the image, while both relevant objects lie in a small region on the right.
\methodname{} uses the car as the reference and correctly identifies the person as being to its upper left.
Vision-OPD~\citep{yuan2026vision} recognizes that the person is left of the car but then uses the person's global image position and selects the wrong option.
The baseline reverses the reference direction and places the person on the car's right side.
This case shows that inner and outer loop training helps the Student establish the relation required by the question.
The second case asks for the number of characters on the left side.
The image contains many overlapping characters, while the right side provides distracting visual content.
\methodname{} restricts the count to the requested region and handles partially occluded characters, obtaining the correct count of 18.
Vision-OPD misses or merges several characters, and the baseline omits one character.
This case shows that inner and outer loop training helps the Student focus on the specified region and count instances in dense scenes.
\par\endgroup
\endgroup

\section{Theoretical Analysis}
\label{sec:theoretical-analysis}

We analyze \methodname{} through a single student update.
We first examine how paired virtual updates measure the additional learning gains from visual evidence.
We then derive the meta-gradient of visual token weights and analyze the roles of causal contrast and answer cross-entropy.

\paragraph{Setup.}
We condition on one training iteration and omit the iteration index $k$.
The initial student parameters $\theta$, teacher parameters $\bar\theta$, optimizer state $\omega$, both batches, and sampled student trajectories are held fixed.
The visual features $U_i$ and detached context representations $h_i$ are also fixed.
Any stochastic choices in the paired computations are shared and held fixed.
Teacher parameters remain frozen, while teacher predictions retain their differentiable dependence on visual evidence.
Gradients are column vectors, and derivatives are evaluated where the corresponding maps are differentiable.

Define the student's mean correct-answer probability on the outer batch as follows.
\begin{equation}
R(\vartheta)
=\frac{1}{|\mathcal B_{\out}|}
\sum_{i\in\mathcal B_{\out}}
p_{\vartheta}(a_i\mid I_i,q_i).
\label{eq:theory-answer-score}
\end{equation}
Two distillation gradients and virtual updates are as follows.
\begin{equation}
\begin{aligned}
g^b&=\nabla_{\theta}\mathcal L_{\inn}^b,\\
\theta^b&=\mathcal A(\theta,\omega,g^b),
\qquad b\in\{\on,\off\},
\end{aligned}
\label{eq:theory-virtual-map}
\end{equation}
where $\theta$ contains the trainable student parameters, and $\mathcal A$ is the optimizer map used in the method.

\subsection{Paired Virtual Updates and Evidence Gains}
\label{sec:theory-paired-updates}

The evidence and no-evidence branches perform virtual OPSD updates from the same initial student parameters and optimizer state.
They use the same student-generated response trajectories and differ only in whether the teacher receives Router-constructed visual evidence.
Their paired difference is as follows.
\begin{equation}
\Delta=R(\theta^{\on})-R(\theta^{\off}),
\label{eq:theory-paired-gain}
\end{equation}
where $\theta^{\on}$ and $\theta^{\off}$ denote the student parameters after the virtual updates with and without visual evidence, respectively.
It directly measures the effect of providing this evidence on the student's correct-answer probability after the update, under the shared conditions.

This paired comparison differs from comparing the pre-update student with the student after an evidence-enhanced update.
The latter comparison combines the gain from the distillation update with the additional effect of visual evidence.
The two differences are related as follows.
\begin{equation}
\begin{aligned}
R(\theta^{\on})-R(\theta)
&=\Delta+\bigl[R(\theta^{\off})-R(\theta)\bigr],
\end{aligned}
\label{eq:theory-gain-decomposition}
\end{equation}
where the bracketed term captures the gain from the distillation update without additional visual evidence.
Thus, $\Delta$ directly isolates the incremental effect of visual evidence, using the no-evidence update as the baseline.

\paragraph{Proposition 1. First-order evidence gain.}
Assume $R$ has an $L_R$-Lipschitz continuous gradient in a convex neighborhood containing $\theta$, $\theta^{\on}$, and $\theta^{\off}$. Let $\delta^b=\theta^b-\theta$, then:
\begin{equation}
\Delta
=\nabla R(\theta)^\top
\bigl(\delta^{\on}-\delta^{\off}\bigr)
+\varepsilon,
\label{eq:theory-gain-expansion}
\end{equation}
where the remainder $\varepsilon$ satisfies:
\begin{equation}
|\varepsilon|
\leq\frac{L_R}{2}
\left(\|\delta^{\on}\|^2+\|\delta^{\off}\|^2\right).
\label{eq:theory-gain-remainder}
\end{equation}

\paragraph{Proof.}
For each virtual update branch, a first-order Taylor expansion is given as follows.
\begin{equation}
\begin{aligned}
R(\theta+\delta^b)
&=R(\theta)+\nabla R(\theta)^\top\delta^b+\varepsilon_b,\\
|\varepsilon_b|&\leq\frac{L_R}{2}\|\delta^b\|^2.
\end{aligned}
\end{equation}
Subtracting the two expansions gives Eq.~\eqref{eq:theory-gain-expansion} with $\varepsilon=\varepsilon_{\on}-\varepsilon_{\off}$.
The triangle inequality yields Eq.~\eqref{eq:theory-gain-remainder}.

For small updates, the leading term depends on whether the evidence-induced change in the student update aligns with increasing correct-answer probability.
For a single SGD step with learning rate $\alpha$, this becomes as follows.
\begin{equation}
\Delta
=-\alpha\nabla R(\theta)^\top
\bigl(g^{\on}-g^{\off}\bigr)+\varepsilon.
\label{eq:theory-sgd-gain}
\end{equation}

\subsection{Meta-Gradients for Visual Token Weights}
\label{sec:theory-token-gradients}

Let $M$ collect all visual token weights as follows.
\begin{equation}
M_{i,c}=\sigma(s_{i,c}),
\qquad
E_{i,c}=M_{i,c}u_{i,c}.
\label{eq:theory-token-evidence}
\end{equation}
Router changes the teacher's input through $M$ and $E$, thereby affecting the teacher's predictions and the student's distillation gradient.
The evidence-branch inner-loop gradient is defined as follows.
\begin{equation}
g^{\on}
=
\left.
\nabla_{\theta}\mathcal L_{\inn}^{\on}(\theta,\phi)
\right|_{\theta=\theta_k}.
\label{eq:theory-evidence-gradient}
\end{equation}
The outer objective depends on Router through this path:
\begin{equation}
\begin{gathered}
\phi\longrightarrow M\longrightarrow E
\longrightarrow p^{T,\on}\longrightarrow g^{\on},\\
g^{\on}\longrightarrow\theta^{\on}
\longrightarrow\mathcal L_{\out}.
\end{gathered}
\label{eq:theory-gradient-path}
\end{equation}

The following quantities characterize the effects of token weighting and the virtual update:
\begin{equation}
r_{i,c}
=
\frac{\partial g^{\on}}{\partial M_{i,c}},
\qquad
J_{\mathcal A}
=
\left.
\frac{\partial\mathcal A(\theta,\omega,g)}
{\partial g}
\right|_{g=g^{\on}},
\label{eq:theory-update-jacobian}
\end{equation}
where $\theta$ and $\omega$ are held fixed in the virtual update, and $r_{i,c}$ describes how the weight of a visual token changes the student's distillation gradient.
The Jacobian $J_{\mathcal A}$ describes how this gradient change affects the virtual student parameters.

Under the JSD objective, assume positive predictive probabilities and independent forward computations across examples.
Let $N_i=|\mathcal B_{\inn}|\,|\mathcal T_i|$.
The derivative of the inner-loop gradient with respect to $M_{i,c}$ is as follows.
\begin{equation}
\begin{aligned}
r_{i,c}
&=
-\frac{1}{2N_i}
\sum_{t\in\mathcal T_i}
\sum_{v\in\vocab}
\frac{\partial p^{T,\on}_{i,t}(v)/\partial M_{i,c}}
{p^S_{i,t}(v)+p^{T,\on}_{i,t}(v)}\cdot\nabla_{\theta}p^S_{i,t}(v).
\end{aligned}
\label{eq:theory-jsd-mixed-gradient}
\end{equation}
To obtain this expression, write $p$ and $q$ for the student and teacher distributions at a fixed response prefix.
Using natural logarithms, the JSD derivatives satisfy as follows.
\begin{equation}
\begin{aligned}
\frac{\partial\operatorname{JSD}(p,q)}{\partial p_v}
&=\frac12\log\frac{2p_v}{p_v+q_v},\\
\frac{\partial^2\operatorname{JSD}(p,q)}
{\partial q_w\,\partial p_v}
&=-\frac{\mathbf 1[v=w]}{2(p_v+q_v)}.
\end{aligned}
\label{eq:theory-jsd-partials}
\end{equation}
Applying the chain rule to the batch-averaged distillation gradient gives Eq.~\eqref{eq:theory-jsd-mixed-gradient}.
Thus, a visual token's contribution depends on how it changes teacher predictions and how those predictions affect the student update.

\paragraph{Proposition 2. Local contribution of a visual token weight.}
Assume that the inner loss is twice differentiable with respect to the student
parameters and visual token weights, and that the virtual optimizer map is
differentiable. Let $v_{\out}$ denote the outer-loop gradient and let $c_{i,c}$
denote the local contribution of token $(i,c)$. These quantities and their
resulting derivatives are given as follows.
\begin{equation}
\begin{gathered}
v_{\out}=\nabla_{\theta^{\on}}\mathcal L_{\out},
\qquad
c_{i,c}=-v_{\out}^{\top}J_{\mathcal A}r_{i,c},
\\[3pt]
\frac{\partial\mathcal L_{\out}}{\partial M_{i,c}}
=-c_{i,c},
\qquad
g^{M}_{i,c}
=M_{i,c}(1-M_{i,c})\nabla_{\phi}s_{i,c},
\\[3pt]
\nabla_{\phi}\mathcal L_{\out}
=-\sum_{i,c}c_{i,c}g^{M}_{i,c},
\end{gathered}
\label{eq:theory-token-contribution}
\end{equation}
where $g^{M}_{i,c}=\nabla_{\phi}M_{i,c}$ denotes the gradient of the $(i,c)$-th visual token weight with respect to the Router parameters.

\paragraph{Proof.}
The virtual student parameters depend on the token weight through the
distillation gradient and the optimizer map. Applying the chain rule, therefore
gives as follows.
\begin{equation}
\frac{\partial\theta^{\on}}{\partial M_{i,c}}
=J_{\mathcal A}r_{i,c},
\frac{\partial\mathcal L_{\out}}{\partial M_{i,c}}
=v_{\out}^{\top}J_{\mathcal A}r_{i,c}
=-c_{i,c}.
\label{eq:theory-token-chain}
\end{equation}
Because $M_{i,c}=\sigma(s_{i,c})$, its derivative with respect to the Router
parameters is as follows.
\begin{equation}
\nabla_{\phi}M_{i,c}
=
M_{i,c}(1-M_{i,c})
\nabla_{\phi}s_{i,c}.
\label{eq:theory-token-sigmoid}
\end{equation}
Substituting Eq.~\eqref{eq:theory-token-sigmoid} into the chain rule yields
the Router meta-gradient in Eq.~\eqref{eq:theory-token-contribution}.

With all other weights fixed, $c_{i,c}>0$ means that a sufficiently small
increase in $M_{i,c}$ locally reduces the outer objective, whereas
$c_{i,c}<0$ favors a decrease. Thus, Router receives a learning signal
determined by the effect of visual evidence on student performance after the
virtual update.

\subsection{Roles of Outer-Loop Loss}
\label{sec:theory-outer-objective}

Let $p_{\on}=R(\theta^{\on})$ and $p_{\off}=R(\theta^{\off})$.
Write $C(\theta^{\on})$ for the answer cross-entropy defined in the method.
The outer objective is as follows.
\begin{equation}
\begin{aligned}
\mathcal L_{\out}
&=C(\theta^{\on})+\log\!\left(1+\exp\bigl(\sg[p_{\off}]-p_{\on}\bigr)\right).
\end{aligned}
\label{eq:theory-outer-loss}
\end{equation}
Under the fixed-state convention, the branch without evidence does not depend on Router parameters.
Differentiating the outer objective gives as follows.
\begin{equation}
\begin{aligned}
\nabla_{\phi}\mathcal L_{\out}
&=\nabla_{\phi}C(\theta^{\on})
-\lambda\nabla_{\phi}p_{\on},\\
\lambda&=\sigma(p_{\off}-p_{\on}).
\end{aligned}
\label{eq:theory-loss-gradient}
\end{equation}
When the evidence branch has a lower correct-answer probability than the branch without evidence, $\lambda$ is larger.
The causal contrast term then applies a stronger signal toward increasing $p_{\on}$.
When the evidence branch outperforms the baseline, this signal becomes weaker.
The branch without evidence therefore supplies a comparison baseline and modulates the magnitude of the causal contrast gradient.

Answer cross-entropy directly constrains the evidence-branch student's predictions of individual reference-answer tokens.
It aggregates token log-probabilities within each example, whereas causal contrast uses the mean answer probability across examples.
These different aggregations provide distinct optimization signals.
Together, the two losses connect Router optimization to answer prediction quality and performance relative to the condition without evidence.

\clearpage